\documentclass[lettersize,journal]{IEEEtran}
\usepackage[T1]{fontenc}
\usepackage{amsmath,amssymb}
\usepackage{graphicx}
\graphicspath{{fig/}}
\usepackage{booktabs,multirow,tabularx}
\usepackage[caption=false,font=footnotesize,labelfont=rm,textfont=rm]{subfig}
\usepackage[inline]{enumitem}
\usepackage{cite}
\usepackage{verbatim}

\newtheorem{theorem}{Theorem}
\newtheorem{proposition}{Proposition}
\newtheorem{corollary}{Corollary}
\newtheorem{definition}{Definition}
\newtheorem{remark}{Remark}

\begin{document}

\title{Dynamic Discriminative Residual Experts\\for Continual Adversarial Defense}
\author{Yusen~Chen, Fei~Ye\textsuperscript{*}, Qihe~Liu, Adrian~Bors, Shijie~Zhou and JiGuo Yu, {\em IEEE Fellow}%
\thanks{Yusen Chen, Fei Ye,  Qihe Liu, Shijie Zhou and JiGuo Yu are with the School of Information and Software Engineering, University of Electronic Science and Technology of China (e-mail: 202552090805@std.uestc.edu.cn, feiye@uestc.edu.cn,  qiheliu@uestc.edu.cn, sjzhou@uestc.edu.cn,jiguoyu17@uestc.edu.cn).}%
\thanks{Adrian Bors is with the Department of Computer Science, University of York (e-mail: adrian.bors@york.ac.uk).}%
\thanks{\textsuperscript{*}Equal contribution. Corresponding author: Fei Ye.}}

\markboth{IEEE Transactions on Pattern Analysis and Machine Intelligence}%
{Ye \MakeLowercase{\textit{et al.}}: Dynamic Discriminative Residual Experts for Continual Adversarial Defense}

\maketitle

\begin{abstract}
Adversarial robustness in continual learning remains a challenging problem because new attack distributions arrive sequentially, previous adversarial data are typically unavailable, and test-time attack identities are unknown. Existing adversarial defense methods often assume a fixed threat model or require joint access to multiple attack domains, making them insufficient for continual adversarial defense. In this paper, we propose the Dynamic Discriminative Residual Expert (DDRE) framework, a parameter-efficient mixture-of-experts approach for continual adversarial defense. The key idea is to optimize the base expert to capture stable clean representations at the early stage of training and incrementally creates new experts as residual adaptation components to model adversarial domains. To encourage different experts to capture discriminative and non-redundant perturbation-induced representations, we introduce Multi-Expert Co-Decoupling Optimization (MECDO), which regularizes expert features through Hilbert-Schmidt Independence Criterion-based statistical decoupling. We further propose a self-regulating adaptive weighting strategy to balance classification learning and representation decoupling during training. To handle unknown attack identities, our framework performs Dynamic Expert Expansion and Inference-time Routing (DEIR) by jointly considering prediction confidence and feature-distribution discrepancy. This design enables the model to reuse existing experts for familiar adversarial distributions while allocating new capacity to genuinely novel attacks. The resulting framework provides a unified and scalable solution for continual adversarial defense under sequential attacks.
\end{abstract}

\section{Introduction}

\IEEEPARstart{D}{eep} neural networks have achieved remarkable success in visual recognition, yet their vulnerability to adversarial perturbations remains a major obstacle to reliable deployment \cite{DefenseWithout,AdversarialCLLearner}. Existing adversarial defenses are typically developed under a closed-world assumption, where robustness is optimized against a predefined set of attacks. In practice, however, adversarial threats continuously evolve, while data from previously encountered attacks may no longer be available \cite{AdversarialRandom}. A practical defense system should therefore continually acquire robustness against emerging attacks without forgetting previously learned defenses.

\begin{figure}[t]
      \centering
      \subfloat[Baseline 1\label{fig:noresidual_class}]{%
        \includegraphics[width=0.48\linewidth]{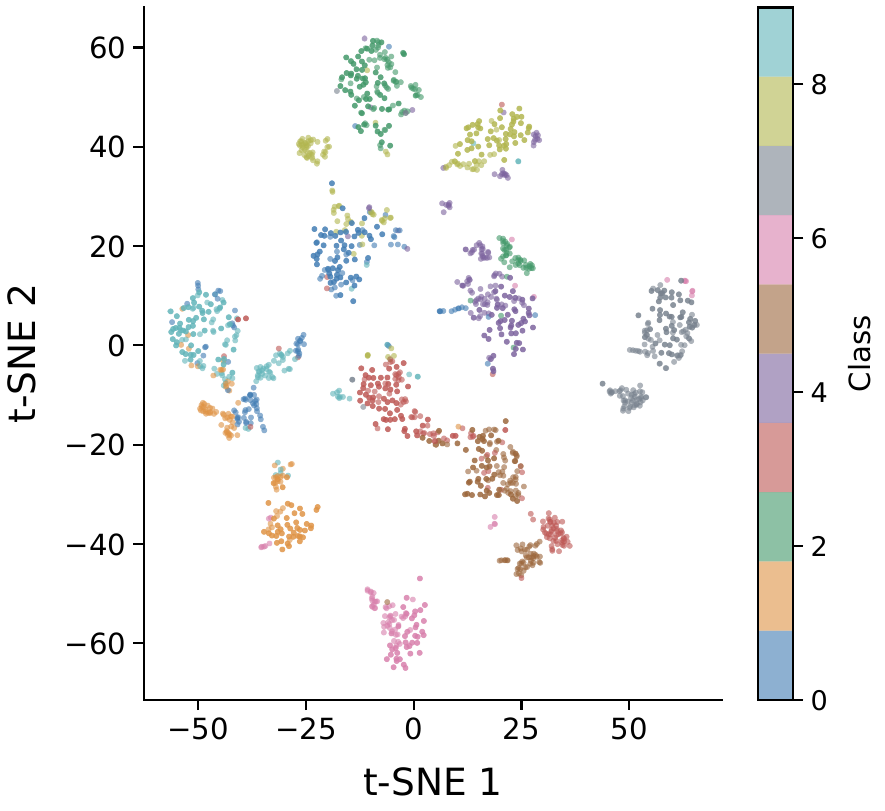}}
      \hfill
      \subfloat[Baseline 2\label{fig:residual_class}]{%
        \includegraphics[width=0.48\linewidth]{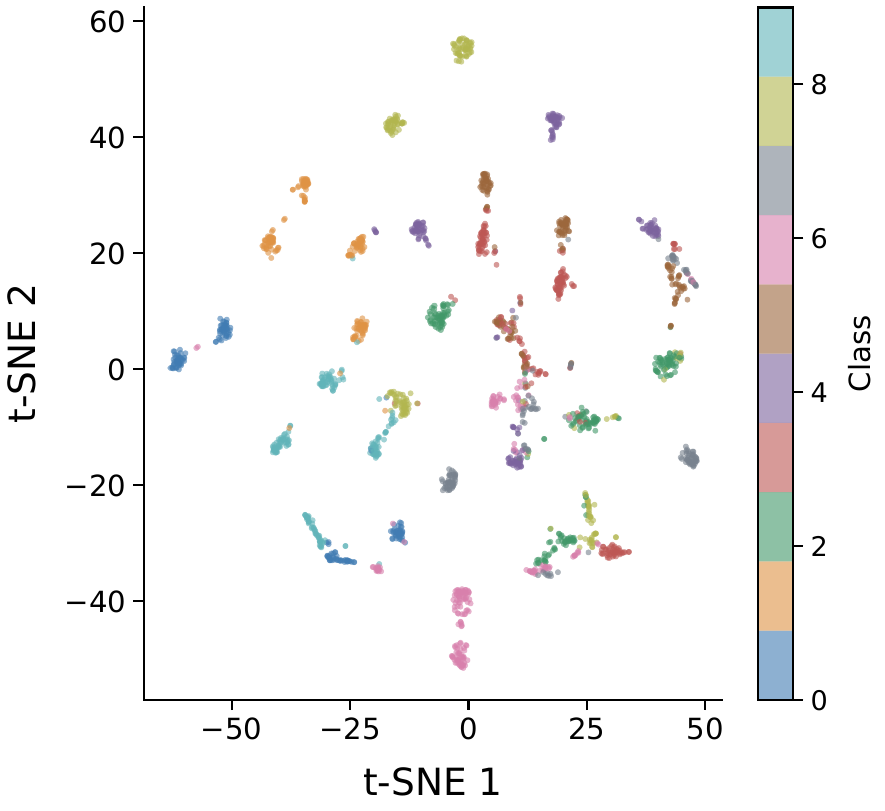}}
      \par
      \subfloat[Baseline 3\label{fig:noresidual_attack}]{%
        \includegraphics[width=0.48\linewidth]{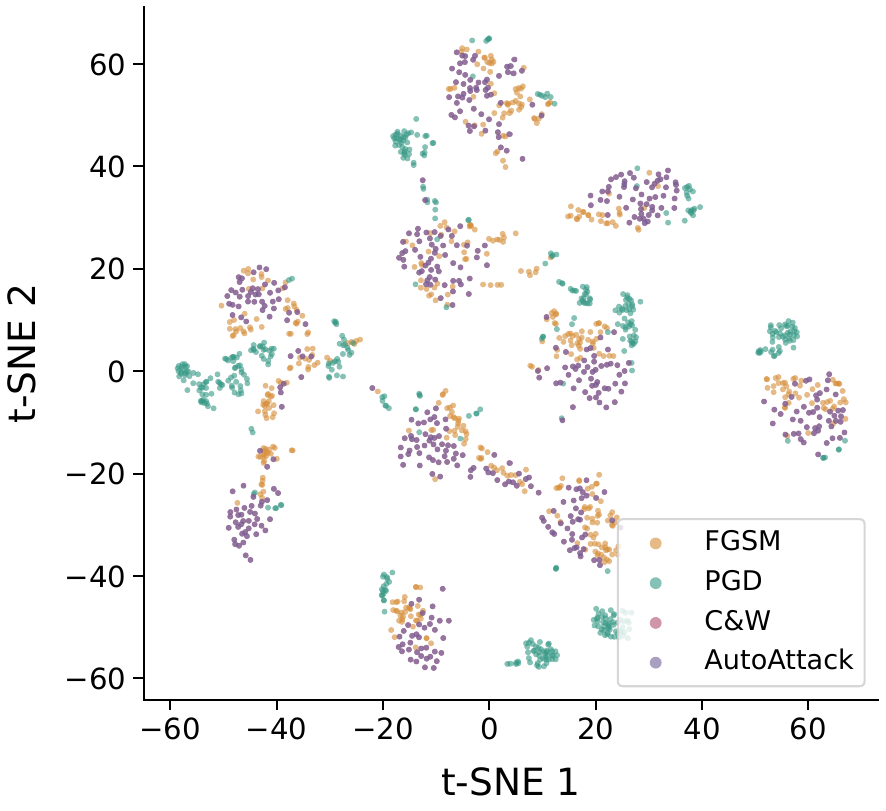}}
      \hfill
      \subfloat[Baseline 4\label{fig:residual_attack}]{%
        \includegraphics[width=0.48\linewidth]{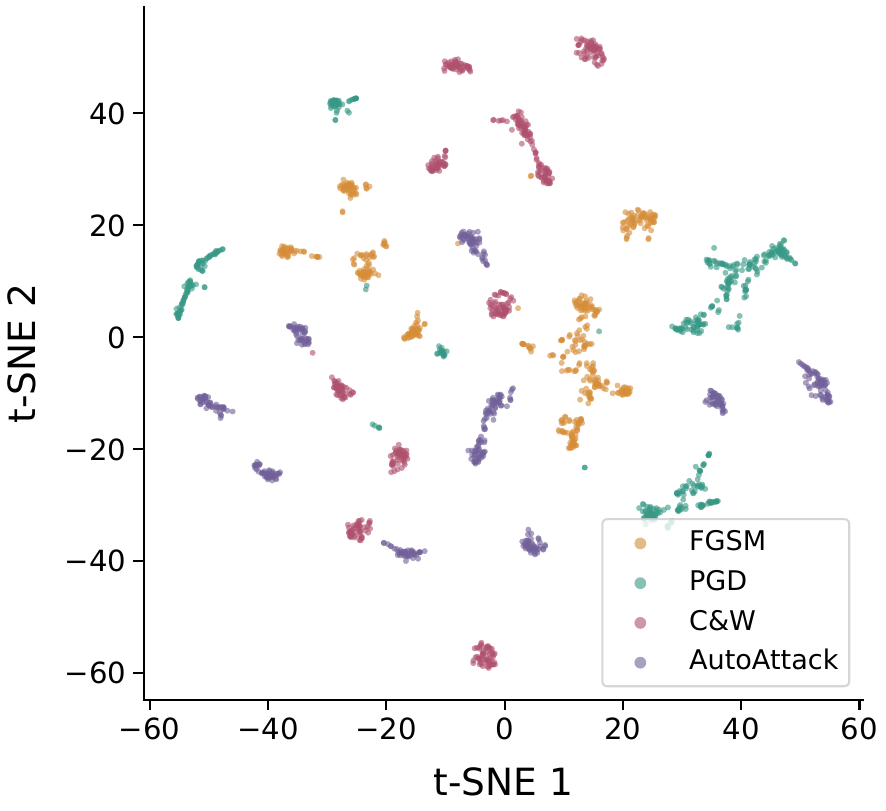}}
      \caption{(a) Baseline 1: Feature distributions across different classes after ablating the residual blocks. (b) Baseline 2: Feature distributions across different classes with residual blocks intact. (c) Baseline 3: Feature distributions across different attack types after ablating the residual blocks. (d) Baseline 4: Feature distributions across different attack types with residual blocks intact.}
\label{interpretability_experiments}
\vspace{-10pt}
  \end{figure}
  
This motivates Continual Adversarial Defense (CAD)~\cite{DefenseWithout}, where a model sequentially learns robustness against evolving attack distributions while preserving previous robustness and clean-data performance~\cite{DefenseWithout}. CAD differs from both conventional adversarial training and continual learning~\cite{Continual_Learning}: tasks arise from different perturbation mechanisms rather than new semantic concepts, previous attack data may be unavailable, and attack identities are unknown at test time~\cite{DefenseWithout}. \textit{Consequently, CAD faces three key questions: what knowledge should be shared across attacks, what should remain attack-specific, and when is additional model capacity actually needed?}

Existing approaches only partially answer these questions. Replay-based methods preserve robustness through stored or synthesized samples, but incur increasing memory costs and may violate privacy constraints~\cite{MemoryReplayGAN}. Parameter-sharing methods avoid memory growth but suffer from catastrophic forgetting~\cite{BatchEnsemble}. Dynamic architectures alleviate interference by introducing task-specific parameters~\cite{LifelongDynamicTS}, yet either grow linearly with the number of attacks or over-share representations across heterogeneous attack distributions~\cite{LifelongInfinite}. More importantly, they generally assume that each new task requires learning a new representation.

Although different attacks in CBD can induce markedly different decision failures, they are generated by perturbing inputs whose semantic identities remain unchanged~\cite{DefenseWithout}. This reveals an important asymmetry in continual adversarial learning. The semantic structure is largely persistent, whereas the attack-induced deviation is evolving. Therefore, Unlike the existing dynamic expansion methods~\cite{Dytox}, we propose to decompose adversarial adaptation into a persistent semantic component learned from clean data and a set of expandable residual components that capture attack-induced deviations, called Dynamic Discriminative Residual Expert (DDRE). Such a decomposition substantially reduces the amount of task-specific capacity required for adaptation and restricts each new learning problem to a lower-complexity hypothesis class. As formalized in our theoretical analysis (Theorem~\ref{thm:residual_gen}), when adversarial adaptation can be represented by a bounded residual transformation, learning the residual yields a tighter generalization bound than independently learning a full expert. This property is particularly desirable in continual settings, where each incoming attack may be observed only for a limited training period. We further empirically demonstrate the effectiveness of residual decomposition in Fig.~\ref{interpretability_experiments}, which shows that without residual components, experts trained only with the cross-entropy loss produce entangled and diffuse feature distributions across both classes (Fig.~\ref{fig:noresidual_class}) and attack types (Fig.~\ref{fig:noresidual_attack}), indicating that vanilla experts fail to handle heterogeneous attack-induced distribution shifts. In contrast, adding lightweight residual components yields clear inter-class boundaries, compact intra-class clusters (Fig.~\ref{fig:residual_class}), and well-separated attack-specific representations (Fig.~\ref{fig:residual_attack}), demonstrating that residual decomposition effectively restores discriminative and structured feature representations.

Residual adaptation alone, however, does not solve CAD. If multiple residual experts converge to highly dependent representations, the system accumulates nominally different but functionally redundant modules. Such representation entanglement weakens specialization and makes expert selection ambiguous. To address this issue, we introduce Multi-Expert Co-Decoupling Optimization (MECDO), which uses the Hilbert--Schmidt Independence Criterion (HSIC) to explicitly reduce statistical dependence between expert representations. A self-regulating adaptive weighting mechanism dynamically controls the strength of this constraint according to the relative optimization state of classification and decoupling, preventing the regularizer from dominating task learning. Selective co-decoupling further concentrates optimization on the most redundant expert relationships rather than uniformly penalizing the entire expert population.

A second challenge is that dynamically creating a new expert per task leads to considerable memory budgets. Different attacks may fall within an existing expert's competence region, while a genuinely novel attack may require additional capacity. We therefore formulate expert expansion as a novelty detection problem in the current competence space, rather than a deterministic response to task arrival. Prediction confidence alone is unreliable because adversarial and out-of-distribution inputs can elicit confidently incorrect predictions. Distributional proximity alone is also insufficient because geometrically similar features may still require different decision boundaries. Our framework consequently evaluates novelty through complementary prediction- and representation-level evidence, jointly considering predictive familiarity and feature-distribution discrepancy. Existing experts are reused when their competence regions sufficiently cover the incoming distribution, while new residual capacity is created only when no current expert provides adequate coverage. The same principle enables task-agnostic inference, where test samples are routed without access to attack identities.

Overall, DDRE provides a unified framework that bridges adversarial robustness and continual learning by treating adversarial evolution as a sequence of residual distribution shifts over a shared semantic space. Our main contributions are summarized as follows:
\begin{enumerate}[label=(\arabic*),leftmargin=*,topsep=3pt,itemsep=1pt,parsep=0pt]
\item We propose a residual-based dynamic expert framework that decomposes adversarial learning into shared clean semantics and task-specific perturbation residuals, enabling parameter-efficient continual adaptation;
\item We introduce MECDO, a statistical independence regularization method that encourages diverse and non-redundant expert representations, together with a self-regulating weighting mechanism for stable optimization;
\item We design a dual-criterion expert expansion and routing strategy that enables task-agnostic inference and adaptive capacity allocation under sequential adversarial shifts.
\end{enumerate}

\section{Related Work}

In continual adversarial defense, AIR uses isotropic and anisotropic pseudo-replay to preserve earlier predictions~\cite{DefenseWithout}.
Adaptive expansion also has precedents in SEMA, which uses distribution shifts to allocate adapters~\cite{wang2025self}, and in Online Discrepancy Distance Learning (ODDL), which uses the discrepancy between incoming data in memory and the existing mixture.\footnote{F. Ye and A. G. Bors, \emph{Task-Free Continual Learning via Online Discrepancy Distance Learning}, Advances in Neural Information Processing Systems, vol.~35, 2022.}
Ye et al.\ add an expert for each new task in both DSEF and AEMM. DSEF uses mutual information to weight features from earlier experts~\cite{ye2025dsef}, while AEMM combines features from fixed and evolving backbones using learned weights~\cite{ye2026aemm}.
Instead, DDRE adapts a residual over a shared clean representation and measures dependence between experts on the current batch.
Earlier attack images are unnecessary for this comparison, and the router selects an expert without a test-time attack label.
When a new attack arrives, DDRE uses prediction confidence and feature discrepancy to decide whether to reuse a residual expert or add one.

\noindent
\textbf{Continual learning (CL)} addresses the loss of previously learned capabilities as models adapt to new data~\cite{plasticityCL}.
Replay revisits earlier experience using stored examples~\cite{zhou2026perturbing,deng2025unlocking,CLBlurry,CLMutual,GCR,TinyLifelong}, generative models~\cite{skiers2025joint}, or class prototypes~\cite{DualPrototypeCL}.
Other work studies the effects of the task schedule~\cite{11192236} and models uncertainty in continual prediction~\cite{NPCL}.
Regularization and gradient projection constrain parameter updates using information from earlier tasks~\cite{Continual_Learning,GradientEpisodic,CLBit,CLNullSpace,VCL,Uncertainty_CL,FlattingCL,eskandar2025star}.
Knowledge distillation uses teacher predictions as targets for later updates~\cite{10.1145/3816731,hasan2025clface,yan2024orchestrate}.
PDFK~\cite{zhou2026perturbing} combines temporal smoothing with consistency regularization to strengthen retention in online CL.
MoE-Adapters++ selects expert adapters dynamically as a vision--language model learns successive tasks~\cite{yu2025moeadapterspp}. Liu et al.\ use neural tangent kernel analysis to motivate an orthogonality constraint on features from different tasks~\cite{liu2026ntkcl}.

\noindent
\textbf{Adversarial defense} includes ensemble-based detection~\cite{AdversarialEnsemble}, input purification or randomization~\cite{ApeGan,AdversarialRandom}, adversarial training~\cite{ExplainingAdv,LASAT,ResistantEnsemble,misclassifiedSamples}, and robust distillation~\cite{AdversarialRobustKD,ReliableAdv}.
For example, CMAP purifies an input before classification by optimizing latent vectors in a pretrained consistency model~\cite{zhang2026cmap}.
Training approaches include learnable attack strategies~\cite{LASAT}, discriminative feature learning~\cite{DeeplyAdv}, and refinements to adversarial training procedures~\cite{BagAdv}.
Distillation methods transfer information through attention~\cite{AGKDBML} or robust soft labels~\cite{RevisitingAdv}.

\noindent
\textbf{Dynamic network architectures} evolve their capacity with incoming data \cite{Adanet}.
Rather than being fixed, the network grows to capture new information while preserving prior knowledge \cite{montanari2026dynamical,li2025theory,wang2025self,ProgressiveNN}.
Freezing parameters of previously learned tasks locks in performance and prevents interference \cite{wang2025self,polikar2001learn++}, while frozen components also enable forward transfer to new tasks.
With Vision Transformer (ViT) \cite{Vit} backbones offering scalability and inherent resistance to forgetting \cite{Dytox,MetaVitCL,Ranpac}, SEMA \cite{wang2025self} achieves sub-linear growth via modular adapter expansion, combining transformer representational power with deployment efficiency.
Additional information is shown in Section~\ref{sec:comparison_methods}.

\section{Methodology}

\begin{figure*}[t]
    \centering
\includegraphics[width=0.99\linewidth]{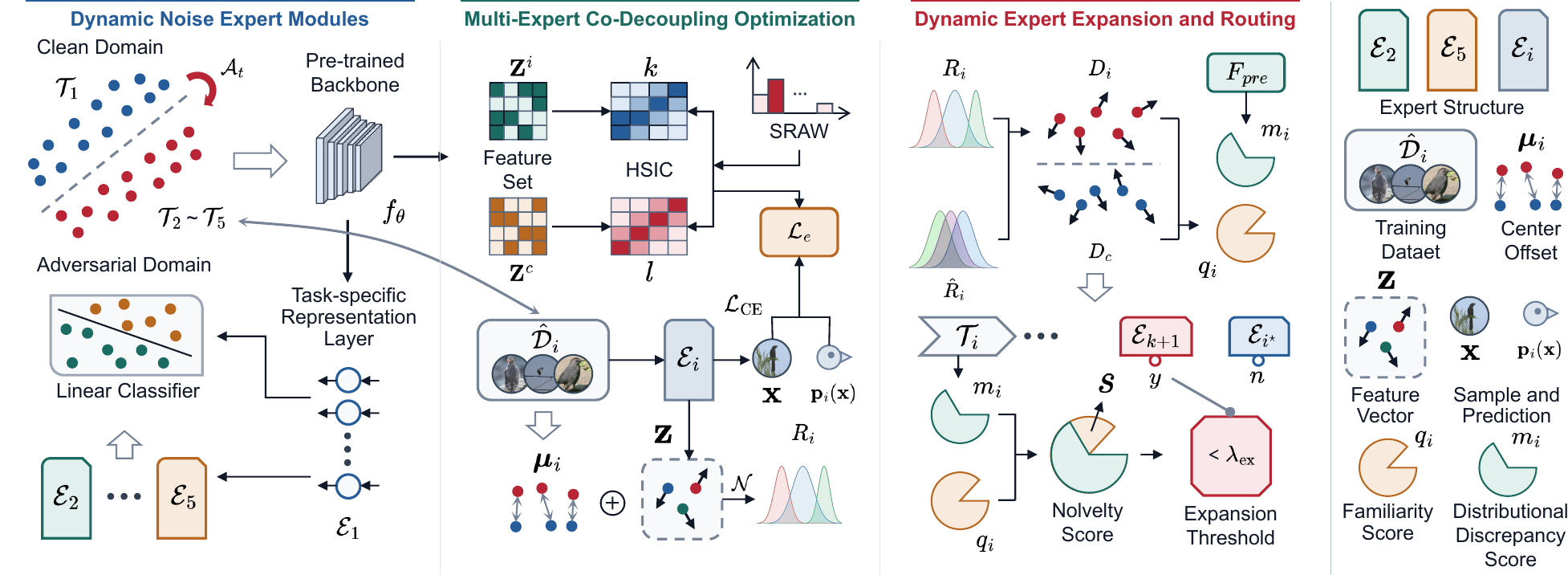} 
\vspace{-10pt}
    \caption{DDRE integrates three key mechanisms: (1) Dynamic Residual Experts decompose each expert into a frozen clean-data base and a learnable residual component for attack-specific adaptation, enabling efficient expansion while preserving robustness. (2) MECDO promotes expert representation decoupling via HSIC regularization with an adaptive weight balancing decoupling and classification objectives. (3) Dynamic Expert Expansion and Routing jointly uses prediction confidence and feature discrepancy to expand experts and route samples without attack identity information. }
    \label{fig:structure}
    \vspace{-10pt}
\end{figure*}

Figure~\ref{fig:structure} shows how the dynamic residual experts, multi-expert co-decoupling optimization, and expert expansion and routing fit together in DDRE.

\subsection{Problem Formulation}
\label{sec:problem_formulation}

We formulate continual adversarial defense as a task-sequential learning problem \cite{DefenseWithout}. Let us define $\mathcal{D} = \{(\mathbf{x}_j, \mathbf{y}_j)\}_{j=1}^{n}$ as the clean training set. Given an ordered set of adversarial attack methods $\{\mathcal{A}_2, \ldots, \mathcal{A}_T\}$, let $g$ denote the source predictor at the time of generation. For a given $g$, attack $\mathcal A_t$ induces the task data
\begin{equation}
    \hat{\mathcal{D}}_t = \left\{ \left( \mathcal{A}_t(\mathbf{x};g),\; \mathbf{y} \right) \mid (\mathbf{x}, \mathbf{y}) \in \mathcal{D} \right\}\,.
\end{equation}

We define the task sequence $\{ \mathcal{T}_1, \ldots, \mathcal{T}_T\}$, where $\mathcal{T}_1$ corresponds to the clean domain (i.e., $\hat{\mathcal{D}}_1 = \mathcal{D}$) and $\mathcal{T}_t$ ($t > 1$) corresponds to the adversarial domain induced by $\mathcal{A}_t$. The learner processes tasks sequentially. When training on $\mathcal{T}_t$, DDRE has access only to current-task examples and retains expert parameters and prototypes from earlier tasks. After training on all tasks, the model is evaluated on held-out test data under all seen attack types as well as the clean setting.

\subsection{Dynamic Discriminative Residual Experts}

Adversarial examples retain the labels of their clean counterparts even when perturbations change their features. Building on dynamic expansion~\cite{Dytox}, we share a clean-trained feature map across attack experts. Each expert learns an additive correction in feature space for its assigned data.

\noindent
\textbf{Architecture.}
Let us define $f_\theta : \mathcal{X} \rightarrow \mathcal{Z}^f$ as a pre-trained backbone that maps an input image $\mathbf{x} \in {\mathcal{X}}$ to its feature representation $\mathbf{z}^f$ over the feature space ${\mathcal{Z}}^f$, where ${\mathcal{X}}$ denotes the input space. Each expert $\mathcal{E}_i$ consists of a task-specific representation layer $f_{\tilde{\omega}_i^f} : \mathcal{Z}^f \rightarrow \mathcal{Z}$ and a linear classifier with softmax output $f_{\tilde{\omega}_i^c} : \mathcal{Z} \rightarrow \Delta^{|\mathcal{Y}|-1}$, where $\mathcal{Y}$ is the class set. The class probabilities for input $\mathbf{x}$ are
\begin{equation}
    \mathbf{p}_i(\mathbf{x}) = f_{\tilde{\omega}_i^c}\!\left( f_{\tilde{\omega}_i^f}\!\left( f_\theta(\mathbf{x}) \right) \right)\,.
\end{equation}

\noindent
\textbf{Base Expert.} In the early stages of training, we optimize the base expert $\mathcal{E}_1$ on the clean task $\mathcal{T}_1$ with parameters $\{\omega_1^f, \omega_1^c\}$ using the standard cross-entropy loss. After clean-task training, both parameter sets are frozen. The feature map with parameters $\omega_1^f$ is shared by all subsequent experts. 

\noindent
\textbf{Residual Expert Construction.}
For the $(i+1)$-th expert ($i \geq 1$), we create a residual parameter set $\omega_{i+1}^f$ and a classifier parameter set $\Tilde{{\omega}}_{i+1}^c$. The feature mapping process of the expert ${\mathcal{E}}_{i+1}$ is defined by:
\begin{equation}
\begin{aligned}
   {\bf z} = f_{{\omega}_{1}^f}(f_{\theta}({\bf x})) +  \Delta_{(i+1)} ({\bf x}) \,,
   \label{eq:mapping}
\end{aligned}
\end{equation}
\noindent where the first term captures the shared clean-domain representation and the second term $\Delta_{(i+1)} ({\bf x}) = f_{{\omega}_{i+1}^f}(f_{\theta}({\bf x}))$ is the learned residual feature vector. In order to simplify notation, we employ $f_{{\Tilde{{\omega}}}_{i+1}^f}(f_{\theta}({\bf x}))$ to denote the feature mapping process defined in Eq.~\eqref{eq:mapping}, where ${\Tilde{{\omega}}}_{i+1}^f = \{{{{\omega}}}_{1}^f, {{{\omega}}}_{i+1}^f \}$. When a task triggers expansion, training updates only the new residual and classifier $\{\omega_{i+1}^f, {\Tilde{\omega}}_{i+1}^c\}$. The backbone, clean base, and earlier experts remain fixed during expansion.

\subsection{Multi-Expert Co-Decoupling Optimization}

On the same perturbed inputs, different experts can learn similar features. Multi-Expert Co-Decoupling Optimization (MECDO) trains the active expert to classify those inputs while penalizing dependence between its features and those of selected experts. Each comparison uses the same batch from the current task for both experts. An earlier expert thus supplies a reference representation even when its training images are unavailable.

\noindent
\textbf{Feature Independence Measure.}
For a mini-batch $\mathcal{B} = \{\mathbf{x}_1, \ldots, \mathbf{x}_b\}$, the expert $\mathcal{E}_i$ produces the feature set:
\begin{equation}
    \mathbf{Z}^i = \left\{ \mathbf{z}_j^i \mid \mathbf{z}_j^i = f_{\tilde{\omega}_i^f}\!\left( f_\theta(\mathbf{x}_j) \right),\; \mathbf{x}_j \in \mathcal{B} \right\}\,.
\end{equation}

We measure dependence between the representations of experts $\mathcal{E}_i$ and $\mathcal{E}_c$ with the Hilbert--Schmidt Independence Criterion (HSIC)~\cite{DHSIC}. With Gaussian kernels, population HSIC vanishes exactly when the two representations are independent. Its differentiable mini-batch estimate penalizes dependence on paired features from the same images.

Let us define $k : \mathcal{Z} \times \mathcal{Z} \rightarrow \mathbb{R}$ and $l : \mathcal{Z} \times \mathcal{Z} \rightarrow \mathbb{R}$ as the reproducing kernels on the feature spaces of experts $\mathcal{E}_i$ and $\mathcal{E}_c$, respectively. HSIC is defined as the squared Hilbert-Schmidt norm of the cross-covariance operator:
\begin{equation}
\begin{aligned}
    &\mathcal{L}_{\text{HSIC}}(\mathbf{Z}^i, \mathbf{Z}^c) = \left\| C_{\mathbf{z}^i, \mathbf{z}^c} \right\|_{HS}^2 \\
    &= \mathbb{E}\!\left[ k(\mathbf{z}^i, \hat{\mathbf{z}}^i)\, l(\mathbf{z}^c, \hat{\mathbf{z}}^c) \right] + \mathbb{E}\!\left[ k(\mathbf{z}^i, \hat{\mathbf{z}}^i) \right] \mathbb{E}\!\left[ l(\mathbf{z}^c, \hat{\mathbf{z}}^c) \right] \\
    &\quad - 2\,\mathbb{E}_{\mathbf{z}^i, \mathbf{z}^c}\!\left[ \mathbb{E}_{\hat{\mathbf{z}}^i}\!\left[ k(\mathbf{z}^i, \hat{\mathbf{z}}^i) \right] \mathbb{E}_{\hat{\mathbf{z}}^c}\!\left[ l(\mathbf{z}^c, \hat{\mathbf{z}}^c) \right] \right]\,,
\end{aligned}
\end{equation}
where $(\mathbf z^i,\mathbf z^c)$ and $(\hat{\mathbf z}^i,\hat{\mathbf z}^c)$ are independent draws from the joint feature distribution. In practice, we use an unbiased mini-batch estimator with Gaussian radial basis function kernels.\footnote{L. Song, A. Smola, A. Gretton, J. Bedo, and K. Borgwardt, \emph{Feature Selection via Dependence Maximization}, Journal of Machine Learning Research, vol.~13, pp.~1393--1434, 2012.}

\noindent
\textbf{Joint Training Objective.}
Assume the framework currently contains $K$ experts. When optimizing expert $\mathcal{E}_i$ on its assigned task, the training loss combines cross-entropy classification with HSIC-based decoupling loss term:
\begin{equation}
    \mathcal{L}_e(\mathcal{E}_i, \mathcal{B}) = \mathcal{L}_{\text{CE}}(\mathcal{E}_i, \mathcal{B}) + \lambda\, \mathcal{L}_r(\mathcal{E}_i, \mathcal{B})\,,
    \label{eq:joint_loss}
\end{equation}
where $\mathcal{L}_{\text{CE}}(\mathcal{E}_i, \mathcal{B})$ and $ \mathcal{L}_r(\mathcal{E}_i, \mathcal{B})$ are defined by:
\begin{equation}
    \mathcal{L}_{\text{CE}}(\mathcal{E}_i, \mathcal{B}) = -\frac{1}{|\mathcal{B}|} \sum_{t=1}^{|\mathcal{B}|} \sum_{t'=1}^{|\mathcal{Y}|} \mathbf{y}_t[t'] \log \mathbf{p}_i(\mathbf{x}_t)[t']\,,
\end{equation}
\begin{equation}
    \mathcal{L}_r(\mathcal{E}_i, \mathcal{B}) = \frac{1}{K-1} \sum\nolimits_{\substack{c=1 \\ c \neq i}}^{K} \mathcal{L}_{\text{HSIC}}(\mathbf{Z}^i, \mathbf{Z}^c)\,,\quad K>1\,.
    \label{eq:Decoupling}
\end{equation}
$\lambda$ represents a hyperparameter to balance the two loss terms.

\noindent
\textbf{Self-Regulating Adaptive Weight (SRAW).}
The relative magnitudes of $\mathcal{L}_{\text{CE}}$ and $\mathcal{L}_r$ can change during training. SRAW sets the coefficient of the decoupling loss using their ratio at training step $t$,
\begin{equation}
    r_t = \frac{\mathcal{L}_r}{\mathcal{L}_{\text{CE}} + \epsilon}\,, \quad \epsilon = 10^{-8}\,.
\end{equation}
By using the loss ratio, the adaptive weight is computed via a sigmoid gating function:
\begin{equation}
    \label{eq:sraw_gate}
    w_t = \sigma\!\left( -\alpha(r_t - \beta) \right) = \frac{1}{1 + \exp\!\left( \alpha(r_t - \beta) \right)}\,,
\end{equation}
where $\alpha>0$ sets the transition sharpness and $w_t=1/2$ at $r_t=\beta$. As the regularizer grows relative to the classification loss, its gate decreases. We smooth the gate across mini-batches with an exponential moving average,
\begin{equation}
    \label{eq:sraw_ema}
    \hat{w}_t = \rho\, \hat{w}_{t-1} + (1 - \rho)\, w_t\,, \quad \hat{w}_0 = 1\,,
\end{equation}
where $\rho \in (0, 1)$ is the momentum coefficient. By replacing the fixed hyperparameter $\lambda$ with the adaptive weight, the final training objective defined in Eq.~\eqref{eq:joint_loss} can be rewritten as:
\begin{equation}
\mathcal{L}_e(\mathcal{E}_i, \mathcal{B}) = \mathcal{L}_{\text{CE}}(\mathcal{E}_i, \mathcal{B}) + \hat{w}_t\, \mathcal{L}_r(\mathcal{E}_i, \mathcal{B})\,.
\end{equation}
\noindent\textit{Remark.} The gate parameters $(\alpha,\beta,\rho)$ are shared across tasks. Their experimental settings are given in Section~\ref{sec:ddre_hyperparameters}.

\noindent
\textbf{Selective Co-Decoupling Optimization.} Scoring the active expert against the other $K-1$ experts requires $K-1$ pairwise HSIC estimates. We use these scores to concentrate the regularization on pairs with the strongest estimated dependence. For the active expert $\mathcal{E}_i$ and each other expert $\mathcal{E}_c$, the score is
\begin{equation}
\begin{aligned}
\label{eq:score}
F_{\rm score}( {\mathcal{E}}_i, {\mathcal{E}}_c) = {\mathcal{L}}_{\rm HSIC}({\bf Z}^i, {\bf Z}^c)\,.
\end{aligned}
\end{equation}
A larger score in Eq.~\eqref{eq:score} indicates stronger empirical dependence on the current batch. With $K$ experts including the active expert, we select the $m=\min(\lambda_n,K-1)$ other experts with the highest scores and denote their indices by $\mathbf V=(v_1,\ldots,v_m)$. For $m>0$, the decoupling loss is
\begin{equation}
\begin{aligned}
 \mathcal{L}'_r(\mathcal{E}_i,\mathcal{B}) = \frac{1}{m}
 \sum_{c=1}^{m}\mathcal{L}_{\text{HSIC}}(\mathbf{Z}^i,\mathbf{Z}^{v_c})\,.
    \label{eq:DecouplingAdaptive}  
\end{aligned}
\end{equation}
\noindent With selective co-decoupling, $\mathcal{L}'_r$ replaces $\mathcal{L}_r$ in the loss and its adaptive weight. When only the clean expert exists, there are no expert pairs and training uses the classification loss alone.

\noindent
\textbf{Expert Distribution Characterization.}
For a task $\mathcal{T}_t$ assigned to expert $\mathcal{E}_i$, we summarize the trained expert's features on $\hat{\mathcal{D}}_t$ with a Gaussian. The mean and regularized covariance are
\begin{equation}
    \boldsymbol{\mu}_i = \frac{1}{|\hat{\mathcal{D}}_t|} \sum\nolimits_{(\mathbf{x}, \mathbf{y}) \in \hat{\mathcal{D}}_t} f_{\tilde{\omega}_i^f}\!\left( f_\theta(\mathbf{x}) \right)\,,
\end{equation}
\begin{equation}
    \boldsymbol{\Sigma}_i = \frac{1}{|\hat{\mathcal{D}}_t|} \sum\nolimits_{(\mathbf{x}, \mathbf{y}) \in \hat{\mathcal{D}}_t} (\mathbf{z} - \boldsymbol{\mu}_i)(\mathbf{z} - \boldsymbol{\mu}_i)^\top + \delta \mathbf{I}\,,
\end{equation}
where $\delta>0$ makes the covariance positive definite and $\mathbf z$ is the feature vector of $\mathbf{x}$ under expert $\mathcal{E}_i$. We store $R_i = \mathcal{N}(\boldsymbol{\mu}_i, \boldsymbol{\Sigma}_i)$ as the reference distribution for the expansion decision and use its mean for inference-time routing.

\subsection{Dynamic Expert Expansion and Routing}

When a new task $\mathcal{T}_{t+1}$ arrives, the system must determine whether existing experts can handle the incoming distribution or a new expert is required. A fundamental design question in any dynamic expansion-based continual learning system is the capacity allocation problem: how many experts are needed, and which tasks should share an expert? 

An expert can assign high confidence to an incorrect prediction, and similar feature distributions can have different class boundaries. For each expert, we therefore measure both its confidence on the incoming task and the discrepancy between its current feature statistics and its stored prototype.

\noindent
\textbf{Prediction-based Familiarity.}
For a given data batch ${\mathcal{B}}=\{ {\bf x}_1,\cdots, {\bf x}_b \}$ from the new task, expert $\mathcal{E}_i$ produces prediction $\{{\mathbf{p}}_i(\mathbf{x}_1),\cdots, {\mathbf{p}}_i(\mathbf{x}_b) \}$. We define the familiarity score as its mean maximum softmax probability over the batch,
\begin{equation}
    q_i = \frac{1}{b} \sum\nolimits^b_{c=1} \big\{ \max\nolimits_{j}\; \mathbf{p}_i(\mathbf{x}_c)[j] \big\} \,.
\end{equation}
A larger $q_i$ means the expert assigns more probability, on average, to its predicted class.

\noindent
\textbf{Feature Distribution Discrepancy.}
For each expert $\mathcal{E}_i$, we map the new task batch through its feature extractor and fit the Gaussian $\hat{R}_i = \mathcal{N}(\hat{\boldsymbol{\mu}}_i, \hat{\boldsymbol{\Sigma}}_i)$. We measure discrepancy using the squared 2-Wasserstein distance \cite{WassersteinDistance} between this Gaussian and the stored prototype,
\begin{equation}
\begin{aligned}
    D_i &= W^2_2(R_i, \hat{R}_i) = \left\| \boldsymbol{\mu}_i - \hat{\boldsymbol{\mu}}_i \right\|_2^2 \\
    &+ \operatorname{tr}\!\left( \boldsymbol{\Sigma}_i + \hat{\boldsymbol{\Sigma}}_i - 2\left( \boldsymbol{\Sigma}_i^{1/2}\, \hat{\boldsymbol{\Sigma}}_i\, \boldsymbol{\Sigma}_i^{1/2} \right)^{1/2} \right)\,.
\end{aligned}
\end{equation}
We normalize these distances across experts to obtain a relative discrepancy score,
\begin{equation}
    m_i =  \frac{D_i - \min_c D_c}{\max_c D_c - \min_c D_c + \epsilon} \;\in [0, 1]\,,
\end{equation}
where a larger value indicates a greater discrepancy relative to the other experts. The nearest expert has $m_i=0$ even when all prototypes are far from the incoming batch.

\noindent
\textbf{Expansion Decision.}
For each expert, confidence increases the familiarity score and relative feature discrepancy decreases it. DDRE takes the largest such score,
\begin{equation}
    s = \max_{i=1,\ldots,K}\; \Big\{ \frac{q_i - m_i}{2} \Big\} \,,
    \label{eq:novelty_score}
\end{equation}
and creates a new expert when the following criterion is met
\begin{equation}
    s < \lambda_{\text{ex}}\,.
    \label{eq:expansion_criterion}
\end{equation}
Here $\lambda_{\text{ex}}$ is the expansion threshold. For $C$ classes, the expert with minimum $D_i$ has $m_i=0$ and $q_i\geq 1/C$, so $1/(2C)\leq s\leq 1/2$. We search $(0,0.5)$ for adaptive thresholds and use $\lambda_{\text{ex}}=1$ as an always-expand control.

\noindent
\textbf{Expert Selection for Reuse.}
If the expansion criterion is not met (i.e., $s \geq \lambda_{\text{ex}}$), the new task is assigned to the existing expert with the highest score,
\begin{equation}
    i^\star = \underset{i=1,\ldots,K}{\operatorname{argmax}}\; \Big\{ \frac{q_i - m_i}{2} \Big\} \,,
    \label{eq:expert_selection}
\end{equation}
where the maximum identifies the expert assigned to the task. When a residual expert is reused, its residual parameters are updated on the new task data. The backbone and clean base remain frozen during this update.

\noindent
\textbf{Inference-time Expert Routing.}
At test time, DDRE selects an expert for each sample using feature-space proximity and predictive entropy, without a task label.

For a test sample $\mathbf{x}$, each expert ${\mathcal{E}}_i$ computes its feature representation and prediction:
\begin{equation}
    \mathbf{z}_i = f_{\tilde{\omega}_i^f}\!\left( f_\theta(\mathbf{x}) \right)\,, \quad d_i = \left\| \mathbf{z}_i - \boldsymbol{\mu}_i \right\|_2\,,
\end{equation}
\begin{equation}
    H_i = -\sum\nolimits_{t'=1}^{|\mathcal{Y}|} \mathbf{p}_i(\mathbf{x})[t'] \log \mathbf{p}_i(\mathbf{x})[t']\,.
\end{equation}
A small $d_i$ indicates that the sample falls near the centroid of expert $\mathcal{E}_i$'s training distribution. A low $H_i$ indicates a confident prediction made by the $i$-th expert. These two quantities give the per-sample routing rule
\begin{equation}
    k^\star = \underset{i=1,\ldots,K}{\operatorname{argmin}}\; \left\{ d_i + \lambda_u\, H_i \right\}\,,
    \label{eq:routing}
\end{equation}
where $\lambda_u > 0$ balances the contribution of predictive uncertainty relative to feature distance. The selected expert $\mathcal{E}_{k^\star}$ produces the final prediction for $\mathbf{x}$.

\section{Theoretical Analysis}

In this section, we analyze the generalization bound of residual expert construction (Section~\ref{sec:theory_residual}), dependence between expert features (Section~\ref{sec:theory_hsic}), the routing error bound (Section~\ref{sec:theory_routing}), and retention by frozen experts (Section~\ref{sec:theory_forgetting}). We then examine computational complexity (Section~\ref{sec:theory_complexity}), expansion decision consistency (Section~\ref{sec:theory_expansion}), and the response of the Self-Regulating Adaptive Weight to a sustained loss ratio (Section~\ref{sec:theory_sraw}).

\subsection{Generalization Bound for Residual Expert Construction}
\label{sec:theory_residual}

We compare the generalization bounds for a learned residual and a full feature map on a shared frozen backbone. For linear maps, the complexity term is smaller when the residual has a smaller parameter-norm budget.

\begin{theorem}[Residual Expert Generalization Bound]
\label{thm:residual_gen}
Let $f_{\theta}$ be the frozen backbone and $g(\mathbf{x})=f_{\omega_1^f}(f_\theta(\mathbf{x}))$ the frozen clean base, both fixed independently of the evaluation sample below. Fix a unit readout direction $u$. For the $(i+1)$-th expert let $\mathcal{H}_\Delta$ be the class of scalar projections $u^\top\Delta_{i+1}(\mathbf{x})$ with $\|\omega_{i+1}^f\|_F\leq B_\Delta$. Let $\mathcal{H}_{\rm full}$ be the corresponding class of projections of full feature maps with $\|\phi\|_F\leq B_{\rm full}$. Write $s_{i+1}(\mathbf{x})=u^\top(g(\mathbf{x})+\Delta_{i+1}(\mathbf{x}))$. Suppose $\ell$ is $L$-Lipschitz in this score and bounded in $[0,M]$. With probability at least $1-\delta$, for $0<\delta<1$, over an i.i.d.\ sample of size $n$ from a fixed distribution $P$ for the adversarial task, the generalization gap satisfies
\begin{equation}
\begin{aligned}
&\mathbb{E}_{(\mathbf{x},\mathbf{y}) \sim P} \left[ \ell(s_{i+1}(\mathbf{x}), \mathbf{y}) \right] \\
    &\quad {}- \frac{1}{n} \sum\nolimits_{j=1}^n \ell(s_{i+1}(\mathbf{x}_j), \mathbf{y}_j) \\
    &\leq 2L \cdot \mathfrak{R}_n(\mathcal{H}_\Delta) + 3M\sqrt{\frac{\log(2/\delta)}{2n}}\,,
\end{aligned}
\end{equation}
where $\mathfrak{R}_n(\mathcal{H}_\Delta)$ denotes empirical Rademacher complexity on the sampled inputs. Furthermore, if the two classes range over all linear maps on the same backbone features within their respective Frobenius-norm balls and the denominator is positive, then
\begin{equation}
\frac{\mathfrak{R}_n(\mathcal{H}_\Delta)}{\mathfrak{R}_n(\mathcal{H}_{\text{full}})} = \frac{B_\Delta}{B_{\text{full}}}\,.
\end{equation}
\end{theorem}

\begin{IEEEproof}
The proof proceeds in three steps.

\textbf{Step 1: Standard Rademacher Bound.}
By the standard Rademacher complexity-based generalization bound \cite{domainTheory}, for any hypothesis class $\mathcal{H}$ with loss bounded in $[0, M]$, with probability at least $1-\delta$:
\begin{equation}
\begin{aligned}
    &\sup_{h \in \mathcal{H}} \{R(h)-\hat R(h)\} \\
    &\leq 2\mathfrak{R}_n(\ell \circ \mathcal{H}) + 3M\sqrt{\frac{\log(2/\delta)}{2n}}\,,
\end{aligned}
\end{equation}
where $R(h) = \mathbb{E}[\ell(h(\mathbf{x}), \mathbf{y})]$ and $\hat{R}(h) = \frac{1}{n}\sum_j \ell(h(\mathbf{x}_j), \mathbf{y}_j)$.

\textbf{Step 2: Lipschitz Contraction.}
Let $\mathcal S=\{u^\top g+h:h\in\mathcal H_\Delta\}$. Adding the fixed offset $u^\top g(\mathbf x_j)$ on example $j$ preserves the Lipschitz constant of the loss in $h(\mathbf x_j)$. Contraction gives
\begin{equation}
    \mathfrak{R}_n(\ell \circ \mathcal{S}) \leq L \cdot \mathfrak{R}_n(\mathcal{H}_\Delta)\,.
\end{equation}

\textbf{Step 3: Complexity Comparison.}
For the residual expert, the effective feature mapping is $\mathbf{z} = f_{\omega_1^f}(f_\theta(\mathbf{x})) + f_{\omega_{i+1}^f}(f_\theta(\mathbf{x}))$. Since $f_{\omega_1^f}$ is frozen, its contribution is a fixed function and does not contribute to the hypothesis class complexity. The learnable component is solely $\Delta_{i+1}(\mathbf{x}) = f_{\omega_{i+1}^f}(f_\theta(\mathbf{x}))$.

For the linear classes, write $\Delta_{i+1}(\mathbf x)=W_\Delta\mathbf h$ and $g_\phi(\mathbf x)=W_{\rm full}\mathbf h$, where $\mathbf h=f_\theta(\mathbf x)$. Maximizing over each Frobenius-norm ball gives
\begin{equation}
\mathfrak{R}_n(\mathcal H_\Delta)=B_\Delta Q_n,\qquad
\mathfrak{R}_n(\mathcal H_{\rm full})=B_{\rm full}Q_n.
\end{equation}
Here $Q_n=n^{-1}\mathbb E_\sigma\|\sum_j\sigma_j\mathbf h_j\|_2$ for independent random signs $\sigma_j$. Maximizing $\sum_j\sigma_j u^\top W\mathbf h_j$ over $\|W\|_F\leq B$ gives $B\|\sum_j\sigma_j\mathbf h_j\|_2$. If the sampled features satisfy $\|\mathbf h_j\|_2\le C$, Jensen's inequality and $\mathbb E[\sigma_i\sigma_j]=0$ for $i\ne j$ imply $Q_n\leq C/\sqrt n$. Taking the ratio cancels $Q_n$.
\end{IEEEproof}

\begin{remark}
For the linear classes and a fixed readout, Theorem~\ref{thm:residual_gen} gives a smaller complexity term when $B_\Delta<B_{\rm full}$ and $Q_n>0$. Figure~\ref{fig:delta_base} reports feature norms on test images. Extending the bound to the trained multiclass predictor requires control of its learned classification head.
\end{remark}

\subsection{HSIC and Conditions for Expert Distinguishability}
\label{sec:theory_hsic}

We recall the population characterization of statistical independence via HSIC, then state the additional distance conditions needed for routing.

\begin{theorem}[Characterization of Independence via HSIC]
\label{thm:hsic_independence}
Let $\mathbf Z^i$ and $\mathbf Z^c$ be the random feature vectors produced by experts $\mathcal{E}_i$ and $\mathcal{E}_c$ for a common input distribution. Let $k$ and $l$ be Gaussian RBF kernels of positive bandwidth on the respective feature spaces. Then:
\begin{equation}
    \text{HSIC}(\mathbf{Z}^i, \mathbf{Z}^c) = 0 \iff \mathbf{Z}^i \perp\!\!\!\perp \mathbf{Z}^c\,.
\end{equation}
\end{theorem}

\begin{IEEEproof}
A kernel $k$ is characteristic if its mean embedding $\mu(P)=\mathbb E_{\mathbf z\sim P}[k(\mathbf z,\cdot)]$ is injective in $P$. For the Gaussian kernels in the theorem, the cross-covariance operator $C_{\mathbf Z^i,\mathbf Z^c}:\mathcal H_l\to\mathcal H_k$ is
\begin{equation}
\begin{aligned}
    &C_{\mathbf{Z}^i, \mathbf{Z}^c} = \mathbb{E}_{\mathbf{z}^i, \mathbf{z}^c}\left[ \phi_k(\mathbf{z}^i) \otimes \phi_l(\mathbf{z}^c) \right] \\
    &- \mu_k(\mathbf{Z}^i) \otimes \mu_l(\mathbf{Z}^c)
\end{aligned}
\end{equation}
This operator is the difference between the embeddings of the joint law and the product of its marginals under the product kernel $k\otimes l$. The product of the two Gaussian kernels is a Gaussian kernel on the joint feature space after rescaling its coordinates, and hence is characteristic. Its embeddings coincide exactly when the laws coincide, giving the stated equivalence~\cite{DHSIC}.
\end{IEEEproof}

The following proposition gives a separate sufficient condition for distance-based routing.

\begin{proposition}[Distance-Based Routing Separability]
\label{prop:routing_sep}
For an input from the task assigned to expert $k$, let $\mathbf z_i$ be its features under expert $i$ and $d_i=\|\mathbf z_i-\boldsymbol\mu_i\|_2$. Assume $P(d_k>r_k)\leq\eta_k$. For each $i\ne k$ assume the cross-domain deviation $U_i=\|\mathbf z_i-\boldsymbol\mu_k\|_2$ satisfies $P(U_i\ge b_i+t)\le\exp(-t^2/(2v_i^2))$ for $t>0$, with $b_i\ge0$ and $v_i>0$. Set $\Delta_{ki}=\|\boldsymbol\mu_k-\boldsymbol\mu_i\|_2$. Then the probability of selecting the assigned expert via centroid distance satisfies
\begin{equation}
\begin{aligned}
    &P\left( k = \underset{i}{\operatorname{argmin}}\; d_i \right) \\
    &\geq 1-\eta_k-\sum_{i\ne k}\exp\!\left(-\frac{(\Delta_{ki}-r_k-b_i)^2}{2v_i^2}\right),
\end{aligned}
\end{equation}
provided $\Delta_{ki}>r_k+b_i$ for all $i\ne k$.
\end{proposition}

\begin{IEEEproof}
For the assigned expert $\mathcal E_k$, the assumed in-domain radius gives
\begin{equation}
    P\left(\|\mathbf z_k-\boldsymbol\mu_k\|_2>r_k\right)\leq\eta_k .
\end{equation}
On the complementary event, an incorrect expert can tie or improve upon $d_k$ only if its distance is at most $r_k$.

For a competing expert $\mathcal E_i$ on the same input, the triangle inequality gives
\begin{equation}
    d_i = \|\mathbf{z}_i - \boldsymbol{\mu}_i\|_2 \geq \|\boldsymbol{\mu}_k - \boldsymbol{\mu}_i\|_2 - \|\mathbf{z}_i - \boldsymbol{\mu}_k\|_2\,.
\end{equation}

Consequently $d_i\leq r_k$ requires $U_i\geq\Delta_{ki}-r_k$. Applying the assumed tail bound yields
\begin{equation}
\begin{aligned}
    &P(d_i\le d_k,\ d_k\le r_k)\le P(U_i\ge\Delta_{ki}-r_k) \\
    &\leq\exp\!\left(-\frac{(\Delta_{ki}-r_k-b_i)^2}{2v_i^2}\right).
\end{aligned}
\end{equation}

Adding $\eta_k$ and summing over the $K-1$ competitors gives the stated bound.
\end{IEEEproof}

\begin{remark}
HSIC measures the dependence between experts on common inputs. Proposition~\ref{prop:routing_sep} concerns the distribution of cross-domain distances. Even independent representations can have identical means, so distance separation is an additional assumption.
\end{remark}

\subsection{Routing Error Bound}
\label{sec:theory_routing}

We bound the probability that the inference-time router selects an expert other than the one assigned to the task during training.

\begin{definition}[Expert Competence Region]
For expert $\mathcal{E}_i$ with Gaussian prototype $R_i = \mathcal{N}(\boldsymbol{\mu}_i, \boldsymbol{\Sigma}_i)$, define the $\gamma$-competence region as:
\begin{equation}
    \mathcal{C}_i(\gamma) = \left\{ \mathbf{x} \in \mathcal{X} : (\mathbf{z}_i - \boldsymbol{\mu}_i)^\top \boldsymbol{\Sigma}_i^{-1} (\mathbf{z}_i - \boldsymbol{\mu}_i) \leq \gamma \right\}\,,
\end{equation}
where $\mathbf{z}_i=f_{\tilde{\omega}_i^f}(f_\theta(\mathbf{x}))$. Under the model $\mathbf z_i\sim R_i$ in $d$ dimensions, this region has probability $P(\chi^2_d\leq\gamma)$.
\end{definition}

\begin{theorem}[Routing Error Bound]
\label{thm:routing_error}
Let $\mathbf{x}$ be a test sample from a task assigned to expert $k$, and let the routing criterion be $k^\star = \operatorname{argmin}_i \{ d_i + \lambda_u H_i \}$ with $\lambda_u>0$ as in Eq.~\eqref{eq:routing}. Assume:
\begin{enumerate}[label=(A\arabic*)]
    \item Expert $\mathcal{E}_k$ achieves entropy $H_k \leq H_{\max}$ on in-domain samples with probability at least $1 - \delta_H$.
    \item Each competing expert $i\ne k$ has entropy $H_i\ge H_{\min}$ on this task with probability at least $1-\delta_H'$.
    \item For some in-domain radius $r_k\ge0$, the assigned expert satisfies $P(d_k>r_k)\le\delta_d$.
    \item Let $\Delta_{\min}=\min_{i\ne k}\|\boldsymbol\mu_i-\boldsymbol\mu_k\|_2$. For each competitor, $U_i$ satisfies the tail condition of Proposition~\ref{prop:routing_sep} with parameters $b_i,v_i$.
\end{enumerate}
Write $q=\Delta_{\min}-r_k+\lambda_u(H_{\min}-H_{\max})$, $b_*=\max_{i\ne k} b_i$, and $v_*=\max_{i\ne k}v_i$ for $K>1$. Then the routing error probability satisfies
\begin{equation}
\begin{aligned}
    &P(k^\star \neq k) \leq \delta_d + \delta_H + (K-1)\delta_H' \\
    &+ (K-1)\exp\!\left(-\frac{(q-b_*)^2}{2v_*^2}\right),
\end{aligned}
\end{equation}
provided $q>b_*$.
\end{theorem}

\begin{IEEEproof}
The routing selects expert $k$ if $d_k + \lambda_u H_k < d_i + \lambda_u H_i$ for all $i \neq k$. We bound the probability of failure.

\textbf{Step 1: Bounding the correct expert's score.}
Under assumptions (A1) and (A3), with probability at least $1 - \delta_d - \delta_H$:
\begin{equation}
    d_k + \lambda_u H_k \leq r_k + \lambda_u H_{\max}\,.
\end{equation}

\textbf{Step 2: Bounding incorrect experts' scores.}
For $i\ne k$, evaluate the competing expert on the same input. By (A4) and the triangle inequality,
\begin{equation}
    d_i = \|\mathbf{z}_i - \boldsymbol{\mu}_i\|_2 \geq \|\boldsymbol{\mu}_k - \boldsymbol{\mu}_i\|_2 - \|\mathbf{z}_i - \boldsymbol{\mu}_k\|_2\,.
\end{equation}

The cross-domain tail assumption gives $P(U_i\ge q)\leq\exp(-(q-b_i)^2/(2v_i^2))$. When $U_i<q$, the distance obeys
\begin{equation}
    d_i\ge\Delta_{\min}-U_i>\Delta_{\min}-q .
\end{equation}

Together with (A2), except on an event of probability at most $\delta_H'+\exp(-(q-b_i)^2/(2v_i^2))$, this yields
\begin{equation}
    d_i+\lambda_u H_i>(\Delta_{\min}-q)+\lambda_u H_{\min}.
\end{equation}

\textbf{Step 3: Separation condition.}
Correct routing occurs when the correct expert's score is strictly less than all incorrect experts' scores:
\begin{equation}
    r_k+\lambda_u H_{\max}=(\Delta_{\min}-q)+\lambda_u H_{\min},
\end{equation}
by the definition of $q$. Combining the strict lower bound with the upper bound in Step~1 gives
\begin{equation}
    d_k+\lambda_u H_k < d_i+\lambda_u H_i .
\end{equation}
The condition $q>b_*$ ensures the cross-domain tail bound in Step~2 is evaluated at a positive deviation for every competitor.

\textbf{Step 4: Union bound.}
Taking the union bound over all $K-1$ incorrect experts and combining failure probabilities from Steps 1 and 2:
\begin{equation}
\begin{aligned}
    &P(k^\star \neq k) \leq (\delta_d + \delta_H) \\
    &\quad {}+\sum_{i\ne k}\left[\delta_H'+\exp\!\left(-\frac{(q-b_i)^2}{2v_i^2}\right)\right] \\
    &\leq \delta_d + \delta_H + (K-1)\delta_H' \\
    &\quad {}+(K-1)\exp\!\left(-\frac{(q-b_*)^2}{2v_*^2}\right).
\end{aligned}
\end{equation}
This completes the proof.
\end{IEEEproof}

\begin{corollary}[Scaling Behavior]
\label{cor:scaling}
Under the conditions of Theorem~\ref{thm:routing_error}, if the effective separation $q-b_*=\Omega(\sqrt d)$ with feature dimension $d$, and $v_*^2=O(d)$, the cross-domain term in the error bound is at most
\begin{equation}
    (K-1)\exp\bigl(-\Omega(1)\bigr),
\end{equation}
which is bounded for fixed $K$. With $K$ fixed and $(q-b_*)/v_*\to\infty$, the cross-domain term tends to zero.
\end{corollary}

\subsection{Retention by Frozen Experts}
\label{sec:theory_forgetting}

We consider the loss of an earlier expert on fixed inputs while subsequent tasks train other experts.

\begin{theorem}[Zero Forgetting for a Frozen Expert]
\label{thm:zero_forgetting}
Let $\mathcal E_i$ be the expert trained on task $t$. Suppose its feature and classifier parameters, backbone, clean base, and inference state stay fixed from the end of task $t$ through task $T>t$. Direct evaluation of this expert on the same task-$t$ inputs gives
\begin{equation}
\begin{aligned}
    &\mathcal{L}_{\text{CE}}(\mathcal{E}_i, \hat{\mathcal{D}}_t)\Big|_{\text{after task } T} \\
    &= \mathcal{L}_{\text{CE}}(\mathcal{E}_i, \hat{\mathcal{D}}_t)\Big|_{\text{after task } t}.
\end{aligned}
\end{equation}
\end{theorem}

\begin{IEEEproof}
The prediction of expert $\mathcal{E}_i$ on any input $\mathbf{x}$ is:
\begin{equation}
    \mathbf{p}_i(\mathbf{x}) = f_{\tilde{\omega}_i^c}(f_{\tilde{\omega}_i^f}(f_\theta(\mathbf{x})))\,.
\end{equation}
For a residual expert, this expression depends on the backbone $\theta$, the shared base $\omega_1^f$, the residual $\omega_i^f$, and the classifier $\tilde{\omega}_i^c$. The clean expert uses its base representation directly.

When a later task creates a new expert $\mathcal E_j$, the parameter updates have the following form.
\begin{itemize}
    \item $\theta$ is frozen (never updated after pre-training).
    \item $\omega_1^f$ is frozen (fixed after training on $\mathcal{T}_1$).
    \item The earlier expert's residual $\omega_i^f$, when present, stays fixed.
    \item Its classifier $\tilde{\omega}_i^c$ stays fixed.
    \item Only $\omega_j^f$ and $\tilde{\omega}_j^c$ are updated, which do not appear in the computation graph of $\mathbf{p}_i(\mathbf{x})$.
\end{itemize}
Under the stated freezing condition, no argument of $\mathbf p_i(\mathbf x)$ changes between the two checkpoints. Its output and the resulting cross-entropy loss on every fixed input are identical.
\end{IEEEproof}

\begin{remark}
Theorem~\ref{thm:zero_forgetting} applies to direct evaluation of a frozen expert. Reuse updates the selected residual, so its original-task accuracy is measured before and after reuse. End-to-end predictions also depend on which expert the router selects.
\end{remark}

\subsection{Computational Complexity Analysis}
\label{sec:theory_complexity}

\begin{proposition}[Selective Decoupling Complexity Reduction]
\label{prop:complexity}
With $K>1$ experts, let $m=\min(\lambda_n,K-1)$ be the number of selected pairs. For a batch of $b$ feature vectors per expert in $d$ dimensions, differentiating the HSIC terms costs $O(m b^2 d)$ for the selected pairs and $O((K-1)b^2 d)$ for all pairs. For fixed $\lambda_n$, the selected-pair cost is bounded independently of $K$ once the indices are available.
\end{proposition}

\begin{IEEEproof}
Computing HSIC between two sets of $b$ feature vectors of dimension $d$ requires: (i) computing the kernel matrices $\mathbf{K}, \mathbf{L} \in \mathbb{R}^{b \times b}$, each requiring $O(b^2 d)$ operations (pairwise distance computation); (ii) computing the unbiased estimator from the kernel matrices, requiring $O(b^2)$ operations. The dominant cost is $O(b^2 d)$ per expert pair.

Without selective decoupling (Eq.~\eqref{eq:Decoupling}), we compute HSIC between the active expert and all $K-1$ others: total cost $O((K-1) \cdot b^2 d)$.

Given the features of all experts, scoring the $K-1$ candidate pairs in Eq.~\eqref{eq:score} costs $O(K b^2 d)$. Differentiating the selected terms in Eq.~\eqref{eq:DecouplingAdaptive} costs $O(m b^2 d)$. If scores are refreshed every $N$ iterations, the amortized HSIC cost per iteration is defined as
\begin{equation}
    O\left( m \cdot b^2 d + \frac{K \cdot b^2 d}{N} \right)\,.
\end{equation}
For fixed $\lambda_n$, the selected-pair term stays bounded in $K$. The score computation contributes an additional $O(K b^2 d/N)$ per iteration.
\end{IEEEproof}

\subsection{Expansion Decision Consistency}
\label{sec:theory_expansion}

We establish conditions under which the expansion criterion (Eq.~\eqref{eq:expansion_criterion}) agrees with its population decision as the batch size grows.

\begin{theorem}[Expansion Criterion Consistency]
\label{thm:expansion_consistency}
Let $\mathcal T_{\rm new}$ have distribution $P_{\rm new}$. Fix the experts and prototypes. For i.i.d.\ inputs from this task, define $q_i^*$ and $m_i^*$ by substituting population expectations and feature moments into the confidence and normalized discrepancy. Let $s^*=\max_i(q_i^*-m_i^*)/2$. Assume a fixed number of experts and fixed feature dimension, finite fourth feature moments, positive definite population feature covariances and a fixed positive normalization constant $\epsilon$.

As the evaluation batch size $b \rightarrow \infty$, the novelty score (Eq.~\eqref{eq:novelty_score}) satisfies:
\begin{enumerate}[label=(\roman*)]
    \item \textbf{Expansion:} If $s^*<\lambda_{\rm ex}$, then the probability of creating an expert tends to one.
    \item \textbf{Reuse:} If some expert has $(q_i^*-m_i^*)/2>\lambda_{\rm ex}$, then the probability of reusing an expert tends to one.
\end{enumerate}
The score obeys $s-s^*=O_p(b^{-1/2})$. The two decision statements require a nonzero population margin from the threshold.
\end{theorem}

\begin{IEEEproof}
\textbf{Case (i):} Suppose the population score is below the threshold. For each expert,
\begin{itemize}
    \item The mean confidence $q_i$ converges to $q_i^*=\mathbb E_{\mathbf{x}\sim P_{\rm new}}[\max_j\mathbf p_i(\mathbf x)[j]]$ by the law of large numbers.
    \item The feature means and covariance matrices converge to their population counterparts. Continuity of the Gaussian Wasserstein distance and the strictly positive normalization denominator give $m_i\to m_i^*$ in probability.
\end{itemize}
Taking the maximum over finitely many experts gives $s\to s^*$ in probability. Hence $P(s<\lambda_{\rm ex})\to1$. As an example, uniform predictions from every expert give $s^*=1/(2|\mathcal Y|)$, since the nearest expert has zero normalized discrepancy.

\textbf{Case (ii):} Consider an expert with $q_i^*-m_i^*>2\lambda_{\rm ex}$. Its two contributions to the score satisfy
\begin{itemize}
    \item $q_i\to q_i^*$ under the same confidence estimate.
    \item $m_i\to m_i^*$ under the same prototype comparison.
\end{itemize}
Therefore $s\ge(q_i-m_i)/2$ exceeds $\lambda_{\rm ex}$ with probability tending to one. This includes high-confidence predictions at the nearest prototype whenever $q_i^*>2\lambda_{\rm ex}$.

For the rate, the empirical confidence, first moments, and second moments have $O_p(b^{-1/2})$ errors under the moment assumptions. The matrix square root is locally Lipschitz at a positive definite matrix. Minimum, maximum, and normalization with fixed $\epsilon>0$ preserve the rate. The population decision concerns this relative score: adding the same constant to all squared distances leaves each $m_i$ unchanged.
\end{IEEEproof}

\begin{table*}[t]
    \caption{Final CIFAR-10 and CIFAR-100 accuracy (\%, mean $\pm$ standard deviation over three runs). FGSM and PGD use white-box evaluation. CW and AutoAttack transfer from the ViT backbone classifier.}
    \label{tab:Acc1}
      \footnotesize
      \centering
      \setlength{\tabcolsep}{1pt}
      \begin{tabular*}{\textwidth}{@{\extracolsep{\fill}}lcccccccccc@{}}
          \toprule
          \multirow{2}{*}{\textbf{Method}} &
          \multicolumn{5}{c}{\textbf{CIFAR10}} &
          \multicolumn{5}{c}{\textbf{CIFAR100}} \\
          \cmidrule(lr){2-6} \cmidrule(lr){7-11}
          & \textbf{None}  & \textbf{FGSM}  & \textbf{PGD}  & \textbf{CW}  & \textbf{AutoAttack} &
          \textbf{None}  & \textbf{FGSM}  & \textbf{PGD}  & \textbf{CW}  & \textbf{AutoAttack} \\
          \midrule
          DER              &\textbf{96.02\scriptsize$\pm$0.42} &43.90\scriptsize$\pm$4.99 &0.19\scriptsize$\pm$0.13
  &9.57\scriptsize$\pm$4.31 &0.00\scriptsize$\pm$0.00 &84.36\scriptsize$\pm$1.70 &8.33\scriptsize$\pm$4.12 &0.04\scriptsize$\pm$0.06 &0.39\scriptsize$\pm$0.44 &0.00\scriptsize$\pm$0.00 \\
          \addlinespace[1pt]
          DER++            &95.66\scriptsize$\pm$0.77 &45.85\scriptsize$\pm$8.72 &0.13\scriptsize$\pm$0.13
  &10.99\scriptsize$\pm$3.95 &0.00\scriptsize$\pm$0.00 &85.19\scriptsize$\pm$4.34 &10.49\scriptsize$\pm$6.69 &0.03\scriptsize$\pm$0.04 &0.41\scriptsize$\pm$0.18 &0.00\scriptsize$\pm$0.00 \\
          \addlinespace[1pt]
          DER+++refresh    &94.97\scriptsize$\pm$0.58 &73.91\scriptsize$\pm$3.35 &2.68\scriptsize$\pm$1.05 &26.10\scriptsize$\pm$6.70 &0.01\scriptsize$\pm$0.01 &80.34\scriptsize$\pm$1.10 &\textbf{74.19\scriptsize$\pm$6.55} &0.55\scriptsize$\pm$0.44 &1.24\scriptsize$\pm$0.00 &0.43\scriptsize$\pm$0.61 \\
          \addlinespace[1pt]
          DEF              &91.25\scriptsize$\pm$0.27 &68.36\scriptsize$\pm$7.93 &12.14\scriptsize$\pm$4.32 &37.88\scriptsize$\pm$2.36 &0.07\scriptsize$\pm$0.04 &76.08\scriptsize$\pm$1.98 &69.58\scriptsize$\pm$19.77 &0.76\scriptsize$\pm$0.17 &6.18\scriptsize$\pm$5.57 &0.20\scriptsize$\pm$0.23 \\
          \addlinespace[1pt]
          SEMA             &93.28\scriptsize$\pm$0.70 &18.47\scriptsize$\pm$0.51 &0.00\scriptsize$\pm$0.00 &0.03\scriptsize$\pm$0.05 &0.00\scriptsize$\pm$0.00 &54.64\scriptsize$\pm$2.22 &4.19\scriptsize$\pm$0.08 &0.00\scriptsize$\pm$0.00 &0.21\scriptsize$\pm$0.04 &0.00\scriptsize$\pm$0.00 \\
          \addlinespace[1pt]
          IGAT             &69.87\scriptsize$\pm$0.28 &37.94\scriptsize$\pm$0.57 &21.04\scriptsize$\pm$0.41 &42.08\scriptsize$\pm$0.11 &44.96\scriptsize$\pm$0.21 &34.44\scriptsize$\pm$3.37 &15.74\scriptsize$\pm$2.12 &11.65\scriptsize$\pm$0.75 &30.78\scriptsize$\pm$1.27 &30.90\scriptsize$\pm$0.23 \\
          \addlinespace[1pt]
          AIR              &76.65\scriptsize$\pm$0.61 &28.20\scriptsize$\pm$0.78 &15.41\scriptsize$\pm$1.10 &66.58\scriptsize$\pm$0.38 &12.36\scriptsize$\pm$0.94 &50.65\scriptsize$\pm$6.83 &9.21\scriptsize$\pm$7.38 &5.52\scriptsize$\pm$2.85 &27.52\scriptsize$\pm$20.68 &3.96\scriptsize$\pm$2.44 \\
          \addlinespace[1pt]
          DER++AFLC        &87.03\scriptsize$\pm$0.41 &36.16\scriptsize$\pm$1.00 &12.83\scriptsize$\pm$0.28 &25.93\scriptsize$\pm$0.54 &1.38\scriptsize$\pm$0.06 &73.41\scriptsize$\pm$1.56 &16.23\scriptsize$\pm$1.57 &2.83\scriptsize$\pm$0.54 &2.13\scriptsize$\pm$0.30 &0.41\scriptsize$\pm$0.04 \\
          \addlinespace[1pt]
          AAOpt            &75.13\scriptsize$\pm$0.35 &38.89\scriptsize$\pm$0.24 &27.13\scriptsize$\pm$2.40 &69.16\scriptsize$\pm$0.42 &27.31\scriptsize$\pm$1.42 &51.15\scriptsize$\pm$1.71 &14.35\scriptsize$\pm$1.06 &10.14\scriptsize$\pm$1.56 &40.98\scriptsize$\pm$2.04 &6.62\scriptsize$\pm$1.44 \\
          \addlinespace[1pt]
          PDFK             &95.51\scriptsize$\pm$0.18 &46.30\scriptsize$\pm$3.14 &0.52\scriptsize$\pm$0.07 &12.04\scriptsize$\pm$2.29 &0.00\scriptsize$\pm$0.00 &85.63\scriptsize$\pm$0.44 &18.16\scriptsize$\pm$4.16 &0.18\scriptsize$\pm$0.19 &0.98\scriptsize$\pm$0.19 &0.00\scriptsize$\pm$0.00 \\
          \addlinespace[1pt]
          \textbf{OURS}    &92.68\scriptsize$\pm$5.45 &\textbf{74.33\scriptsize$\pm$3.91}
  &\textbf{47.13\scriptsize$\pm$6.38} &\textbf{90.10\scriptsize$\pm$2.10} &\textbf{91.80\scriptsize$\pm$1.50} &\textbf{86.49\scriptsize$\pm$3.02} &55.57\scriptsize$\pm$4.52 &\textbf{47.14\scriptsize$\pm$15.57} &\textbf{81.97\scriptsize$\pm$2.35} &\textbf{82.85\scriptsize$\pm$2.53}
  \\
          \bottomrule
      \end{tabular*}
    \end{table*}

\begin{figure*}[!t]
    \centering
    \subfloat[Clean-task forgetting\label{fig:ForgetRate}]{%
        \includegraphics[trim=0bp -5.9628bp 0bp -4.11773bp,height=0.27\linewidth]{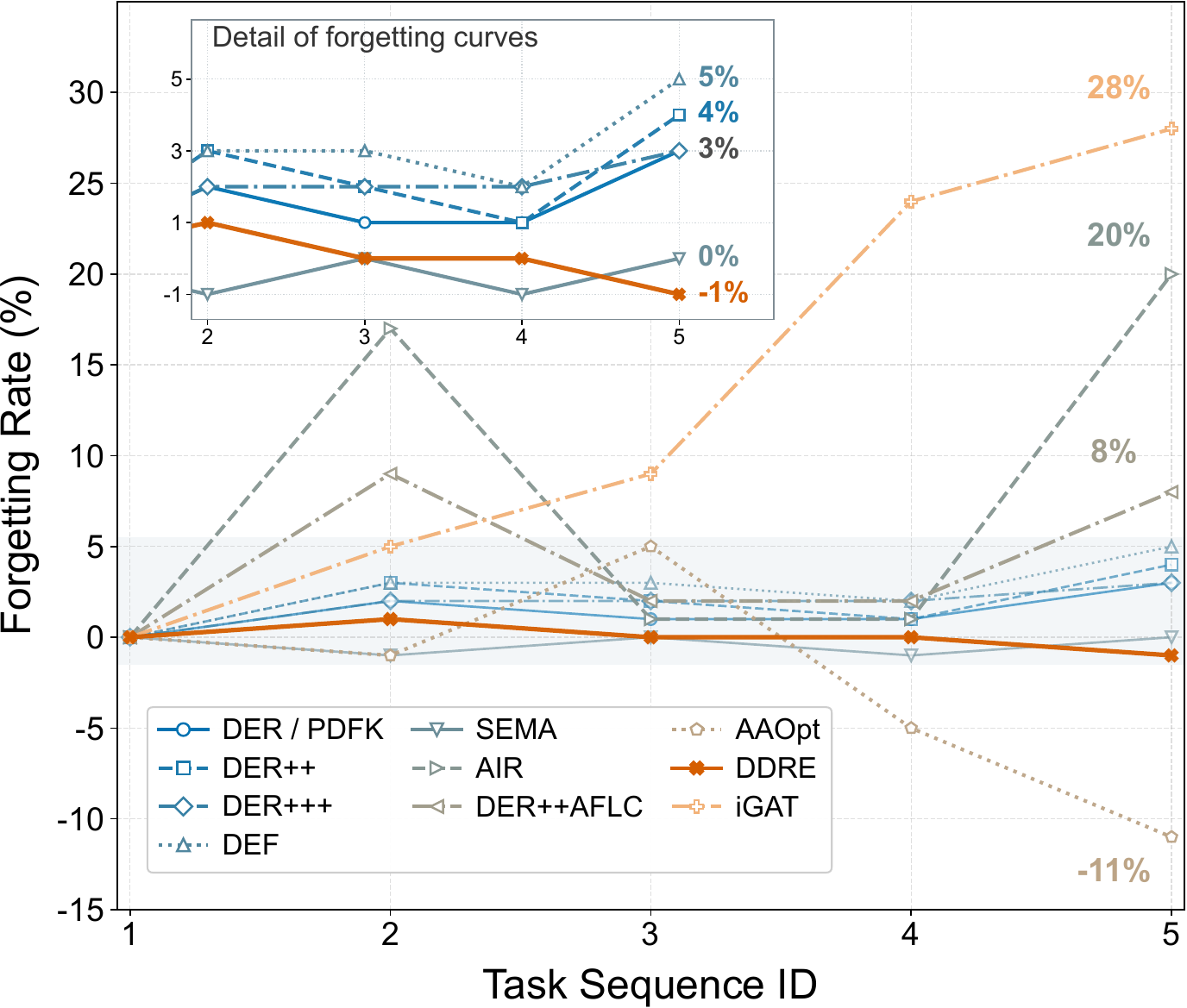}}%
    \hfill
    \subfloat[Residual and base feature norms\label{fig:delta_base}]{%
        \includegraphics[trim=0bp -0.5260bp -3.2400bp -1.6074bp,height=0.27\linewidth]{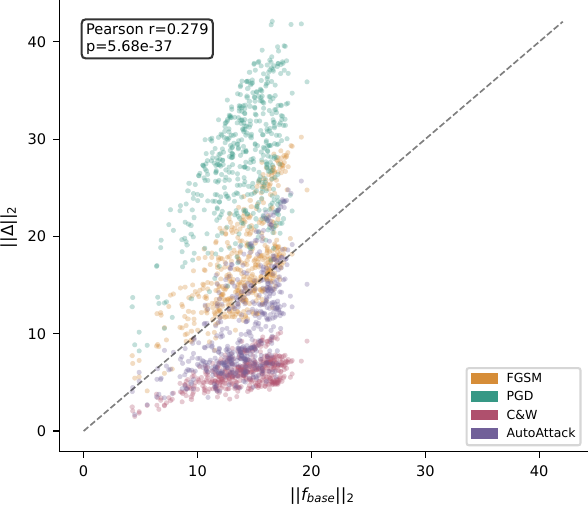}}%
    \hfill
    \subfloat[Memory Usage\label{fig:memoryusage}]{%
        \includegraphics[trim=0bp -16.54465bp 0bp -0.76695bp,height=0.27\linewidth]{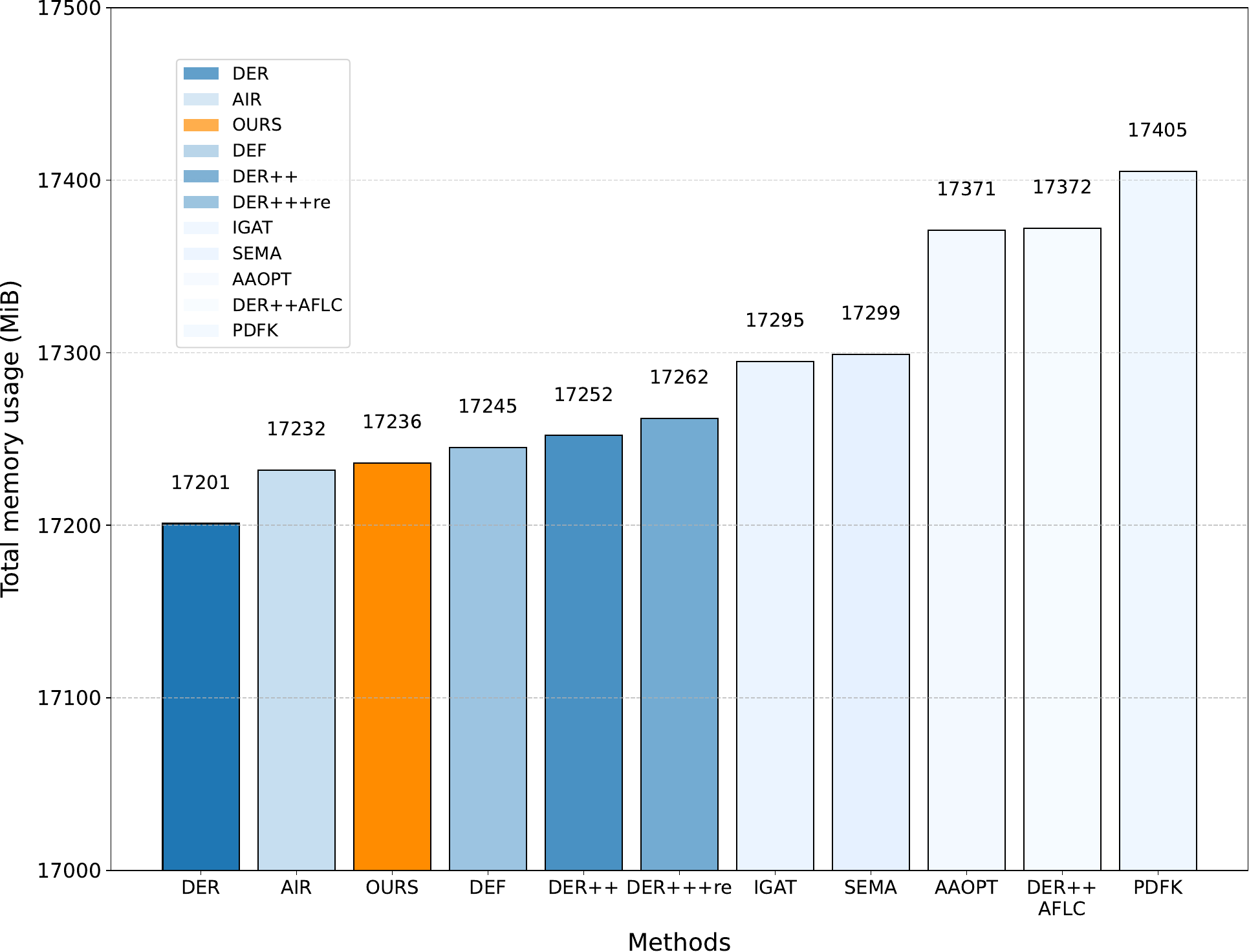}}
    \caption{(a) Relative decrease in clean accuracy over the CIFAR-10 task sequence. (b) Residual norm $\|\Delta\|_2$ versus base feature norm $\|f_{\mathrm{base}}\|_2$ on the plotted attack samples. The dashed line marks equal norms. (c) GPU memory usage on CIFAR-10.}
    \label{analysisResults}
\end{figure*}

\subsection{Convergence Analysis of Self-Regulating Adaptive Weight}
\label{sec:theory_sraw}

We analyze the range of the SRAW weight and its response to a sustained loss ratio.

\begin{theorem}[Bounded Effective Regularization]
\label{thm:sraw_bounded}
Under the SRAW mechanism with parameters $\alpha > 0$, $\beta > 0$, and momentum $\rho \in (0,1)$, the effective regularization weight $\hat{w}_t$ satisfies the following properties with initialization $\hat w_0=1$.
\begin{enumerate}[label=(\roman*)]
    \item \textbf{Boundedness:} $0 < \hat{w}_t \leq 1$ for all $t$.
    \item \textbf{Sustained suppression:} If $r_{\min}=\inf_{t\ge t_0}r_t>\beta$, then for $t\ge t_0$ the weight has the upper bound
    \begin{equation}
        \hat w_t\leq \rho^{t-t_0}+
           (1-\rho^{t-t_0})\sigma[-\alpha(r_{\min}-\beta)],
    \end{equation}
    which tends to $\sigma[-\alpha(r_{\min}-\beta)]<1/2$.
    \item \textbf{Stability:} $|\hat{w}_t - \hat{w}_{t-1}| \leq (1 - \rho)$ for $t\ge1$.
\end{enumerate}
\end{theorem}

\begin{IEEEproof}
\textbf{(i)} Since $\sigma(\cdot) \in (0, 1)$, we have $w_t = \sigma(-\alpha(r_t - \beta)) \in (0, 1)$ for all $t$. The EMA update preserves this bound by induction: $\hat{w}_0 = 1 \leq 1$, and if $\hat{w}_{t-1} \in (0, 1]$, then $\hat{w}_t = \rho \hat{w}_{t-1} + (1-\rho) w_t \in(0,1]$.

\textbf{(ii)} When $r_t > \beta$ persistently, $w_t < \sigma(0) = 1/2$ for all $t \geq t_0$. More precisely, $w_t \leq \sigma(-\alpha(r_{\min} - \beta)) =: w^* < 1/2$. The EMA recursion gives:
\begin{equation}
    \hat{w}_t = \rho^{t-t_0} \hat{w}_{t_0} + (1-\rho) \sum_{s=0}^{t-t_0-1} \rho^s w_{t-s}\,.
\end{equation}
Since $w_{t-s} \leq w^*$ for all $s$ in the summation:
\begin{equation}
    \hat w_t\leq \rho^{t-t_0}+(1-\rho^{t-t_0})w^*. 
\end{equation}
Thus $\limsup_{t\to\infty}\hat w_t\leq w^*$. For a constant ratio $r>\beta$, the recursion gives $\hat w_t-w^*=\rho^{t-t_0}(\hat w_{t_0}-w^*)$ with $w^*=\sigma[-\alpha(r-\beta)]>0$.

\textbf{(iii)} Direct computation:
\begin{equation}
\begin{aligned}
    &|\hat{w}_t - \hat{w}_{t-1}| = |(1-\rho)(w_t - \hat{w}_{t-1})| \\
    &\leq (1-\rho) \cdot 1 = 1 - \rho\,,
\end{aligned}
\end{equation}
since both $w_t$ and $\hat{w}_{t-1}$ are in $(0, 1]$.
\end{IEEEproof}

\begin{theorem}[Weighted Regularization Gradient]
\label{thm:trajectory_stability}
Consider the joint loss $\mathcal{L}_e=\mathcal{L}_{\rm CE}+\hat w_t\mathcal{L}_r$. Treat $\hat w_t$ as a fixed coefficient in the following gradient contribution. Under the sustained ratio condition in Theorem~\ref{thm:sraw_bounded}, for $t\ge t_0$ define $A_t=\rho^{t-t_0}+(1-\rho^{t-t_0})w^*$. The regularization contribution then satisfies
\begin{equation}
\begin{aligned}
    &\|\hat{w}_t \nabla_\omega \mathcal{L}_r\|_2 \\
    &\le A_t\|\nabla_\omega\mathcal L_r\|_2
      \le \|\nabla_\omega\mathcal L_r\|_2,
\end{aligned}
\end{equation}
where $w^*=\sigma[-\alpha(r_{\min}-\beta)]$ and $A_t\le1$.
\end{theorem}

\begin{IEEEproof}
With the coefficient held fixed, $\|\hat w_t\nabla_\omega\mathcal L_r\|_2=\hat w_t\|\nabla_\omega\mathcal L_r\|_2$ because $\hat w_t>0$.

The gate value in the upper bound satisfies
\begin{equation}
    w^*=\frac{1}{1+\exp(\alpha(r_{\min}-\beta))}
       \leq \exp(-\alpha(r_{\min}-\beta)).
\end{equation}
Multiplying the coefficient bound from Theorem~\ref{thm:sraw_bounded} by the regularizer gradient norm gives
\begin{equation}
    \hat w_t\|\nabla_\omega\mathcal L_r\|_2
      \leq A_t\|\nabla_\omega\mathcal L_r\|_2 .
\end{equation}

For a nonzero classification gradient, the corresponding relative bound is
\begin{equation}
\begin{aligned}
    &\frac{\hat{w}_t \|\nabla_\omega \mathcal{L}_r\|_2}{\|\nabla_\omega \mathcal{L}_{\text{CE}}\|_2} \\
    &\leq A_t\,\frac{\|\nabla_\omega\mathcal L_r\|_2}
                           {\|\nabla_\omega\mathcal L_{\rm CE}\|_2}.
\end{aligned}
\end{equation}
The loss ratio controls the coefficient. The magnitude relative to the classification gradient also depends on the two gradient norms.
\end{IEEEproof}

\begin{remark}
An instantaneous loss ratio below $\beta$ gives a gate value above one half. If the ratio stays above $\beta$ by a fixed margin, the smoothed weight eventually stays below one half. For a constant loss ratio, $\rho$ determines the geometric rate at which the weight approaches its gate value.
\end{remark}

\section{Experiments}

\noindent \textbf{Datasets and training details.} We evaluate DDRE on CIFAR-10 and CIFAR-100~\cite{krizhevsky2009learning}, CUB-200~\cite{wah2011caltech}, and ImageNet-R~\cite{hendrycks2021many}. DDRE uses a pretrained Vision Transformer (ViT) backbone~\cite{Vit} on all four datasets.


\noindent \textbf{Adversarial attacks.} We evaluate FGSM, PGD, and AutoAttack (AA) with an $\ell_\infty$ budget of $8/255$. In the four-dataset study, PGD uses 10 steps of $2/255$. CW uses an $\ell_2$ objective with $c=1$, $\kappa=0$, and 100 iterations at a step size of $0.01$.

\begin{table*}[t]
    \caption{Final CUB-200 and ImageNet-R accuracy (\%, mean $\pm$ standard deviation over three runs), with white-box FGSM and PGD and CW and AutoAttack transferred from the ViT backbone classifier.}
    \label{tab:Acc2}
      \footnotesize
      \centering
      \setlength{\tabcolsep}{1pt}
      \begin{tabular*}{\textwidth}{@{\extracolsep{\fill}}lcccccccccc@{}}
          \toprule
          \multirow{2}{*}{\textbf{Method}} &
          \multicolumn{5}{c}{\textbf{CUB200}} &
          \multicolumn{5}{c}{\textbf{ImageNet-R}} \\
          \cmidrule(lr){2-6} \cmidrule(lr){7-11}
          & \textbf{None}  & \textbf{FGSM}  & \textbf{PGD}  & \textbf{CW}  & \textbf{AutoAttack} &
          \textbf{None}  & \textbf{FGSM}  & \textbf{PGD}  & \textbf{CW}  & \textbf{AutoAttack} \\
          \midrule
          DER              &81.09\scriptsize$\pm$0.67 &43.27\scriptsize$\pm$2.86 &4.52\scriptsize$\pm$0.70 &7.56\scriptsize$\pm$1.81 &3.21\scriptsize$\pm$0.66 &53.52\scriptsize$\pm$1.27 &43.02\scriptsize$\pm$3.64 &15.97\scriptsize$\pm$2.38 &23.95\scriptsize$\pm$4.28 &11.45\scriptsize$\pm$2.19 \\
          \addlinespace[1pt]
          DER++            &82.15\scriptsize$\pm$0.23 &42.67\scriptsize$\pm$0.77 &4.22\scriptsize$\pm$0.54 &8.04\scriptsize$\pm$0.11 &3.08\scriptsize$\pm$0.15 &55.32\scriptsize$\pm$1.43 &46.57\scriptsize$\pm$3.85 &19.88\scriptsize$\pm$2.46 &30.17\scriptsize$\pm$1.82 &14.38\scriptsize$\pm$1.12 \\
          \addlinespace[1pt]
          DER+++refresh    &82.31\scriptsize$\pm$1.28 &53.12\scriptsize$\pm$1.62 &20.51\scriptsize$\pm$0.96 &29.50\scriptsize$\pm$1.87 &18.96\scriptsize$\pm$1.51 &60.98\scriptsize$\pm$0.97 &\textbf{46.65\scriptsize$\pm$1.51} &31.08\scriptsize$\pm$1.48 &39.73\scriptsize$\pm$2.62 &24.87\scriptsize$\pm$2.07 \\
          \addlinespace[1pt]
          DEF              &80.72\scriptsize$\pm$0.69 &52.70\scriptsize$\pm$1.17 &22.68\scriptsize$\pm$0.66 &34.24\scriptsize$\pm$1.39 &20.44\scriptsize$\pm$0.81 &64.22\scriptsize$\pm$1.35 &45.78\scriptsize$\pm$2.64 &29.40\scriptsize$\pm$2.12 &43.22\scriptsize$\pm$2.29 &24.48\scriptsize$\pm$1.47 \\
          \addlinespace[1pt]
          SEMA             &\textbf{82.45\scriptsize$\pm$0.94} &8.35\scriptsize$\pm$0.31 &0.00\scriptsize$\pm$0.00 &0.02\scriptsize$\pm$0.03 &0.00\scriptsize$\pm$0.00 &\textbf{65.36\scriptsize$\pm$1.73} &6.25\scriptsize$\pm$0.48 &0.02\scriptsize$\pm$0.03 &0.03\scriptsize$\pm$0.04 &0.01\scriptsize$\pm$0.02 \\
          \addlinespace[1pt]
          IGAT             &33.56\scriptsize$\pm$2.73 &22.13\scriptsize$\pm$1.66 &11.78\scriptsize$\pm$0.72 &26.50\scriptsize$\pm$1.06 &27.32\scriptsize$\pm$0.29 &23.91\scriptsize$\pm$3.42 &16.37\scriptsize$\pm$2.18 &8.64\scriptsize$\pm$0.95 &20.85\scriptsize$\pm$1.37 &21.46\scriptsize$\pm$0.53 \\
          \addlinespace[1pt]
          AIR              &40.11\scriptsize$\pm$4.72 &\textbf{54.28\scriptsize$\pm$3.43} &\textbf{26.32\scriptsize$\pm$3.18} &26.34\scriptsize$\pm$11.27 &15.53\scriptsize$\pm$3.24 &32.85\scriptsize$\pm$5.18 &10.38\scriptsize$\pm$6.24 &3.95\scriptsize$\pm$2.73 &2.77\scriptsize$\pm$1.86 &1.78\scriptsize$\pm$1.35 \\
          \addlinespace[1pt]
          DER++AFLC        &80.61\scriptsize$\pm$0.83 &38.68\scriptsize$\pm$1.15 &23.58\scriptsize$\pm$0.68 &32.38\scriptsize$\pm$0.79 &11.49\scriptsize$\pm$0.38 &60.34\scriptsize$\pm$1.28 &33.58\scriptsize$\pm$1.73 &29.38\scriptsize$\pm$0.97 &39.57\scriptsize$\pm$1.15 &14.83\scriptsize$\pm$0.58 \\
          \addlinespace[1pt]
          AAOpt            &75.78\scriptsize$\pm$0.59 &40.43\scriptsize$\pm$0.37 &22.71\scriptsize$\pm$2.03 &36.36\scriptsize$\pm$1.89 &20.10\scriptsize$\pm$1.38 &60.37\scriptsize$\pm$0.91 &34.26\scriptsize$\pm$0.67 &25.43\scriptsize$\pm$2.51 &39.58\scriptsize$\pm$2.14 &22.65\scriptsize$\pm$1.82 \\
          \addlinespace[1pt]
          PDFK             &80.38\scriptsize$\pm$0.36 &32.38\scriptsize$\pm$3.49 &0.74\scriptsize$\pm$0.12 &5.16\scriptsize$\pm$1.13 &0.00\scriptsize$\pm$0.00 &53.05\scriptsize$\pm$0.52 &33.18\scriptsize$\pm$3.94 &3.05\scriptsize$\pm$0.24 &17.28\scriptsize$\pm$1.62 &0.00\scriptsize$\pm$0.00 \\
          \addlinespace[1pt]
          \textbf{OURS}    &79.39\scriptsize$\pm$0.29 &43.67\scriptsize$\pm$2.82 &24.12\scriptsize$\pm$0.02 &\textbf{45.35\scriptsize$\pm$2.47} &\textbf{74.94\scriptsize$\pm$0.16} &63.52\scriptsize$\pm$3.18 &39.27\scriptsize$\pm$3.37 &\textbf{31.33\scriptsize$\pm$8.64} &\textbf{45.73\scriptsize$\pm$2.28} &\textbf{59.14\scriptsize$\pm$2.17} \\
          \bottomrule
      \end{tabular*}
    \end{table*}

In Tables~\ref{tab:Acc1} and~\ref{tab:Acc2}, FGSM and PGD use white-box evaluation. For DDRE, they target the trained predictor, including its expert routing. CW and AA are generated on the ViT classifier whose backbone DDRE uses during training, with the experts and router outside the generation path. The complete DDRE predictor classifies the resulting held-out images.

DDRE adapts the underlying ViT to successive attack domains. Keeping the CW and AA source fixed lets us measure how well the adapted predictor handles perturbations directed at that same ViT. White-box FGSM and PGD measure its response when the perturbation is computed for the adapted decision rule itself. During this test the selected expert can change with the input, while the weights and stored prototypes remain fixed. Generating a test example therefore requires no further training.

\noindent \textbf{Evaluation.} After each stage, we measure clean accuracy to track forgetting relative to the clean checkpoint. After the final stage, we also report accuracy on each of the four attack tasks (Section~\ref{sec:evaluation_metrics}).

Figure~\ref{fig:ForgetRate} tracks the relative change in CIFAR-10 clean accuracy from the first checkpoint as each attack task is learned. The result shows that DDRE finishes the whole attack sequence with clean accuracy slightly above its initial value, corresponding to approximately one percent relative improvement after learning the four attack tasks.

\noindent\textbf{Residual Component Intensity.}
Fig.~\ref{fig:delta_base} plots the residual feature norm against the base feature norm on individual test samples. Their Pearson correlation is 0.279. Under CW and AutoAttack, most points lie below the diagonal, where the residual correction is smaller than the base feature. The norms in this plot describe feature activations. The budgets compared in Theorem~\ref{thm:residual_gen} are norms of the learned weight matrices.

\noindent\textbf{GPU Memory Usage.}
DDRE uses 17,236~MiB of GPU memory on CIFAR-10 (Fig.~\ref{fig:memoryusage}), the third-lowest measurement among the eleven methods. It uses 35~MiB more than DER (17,201~MiB) and 4~MiB more than AIR (17,232~MiB). PDFK uses 17,405~MiB.

\subsection{Comparison with State-of-the-Art Methods}
\label{sec:main_results}

We compare DDRE with ten methods. The replay baselines are DER and DER++~\cite{DarkCL}, the FGSM replay variant DEF, DER+++refresh~\cite{DER++ADV}, and PDFK~\cite{zhou2026perturbing}, which regularizes predictions on replayed examples. SEMA~\cite{wang2025self} is the adaptive-architecture baseline. The defense methods include iGAT~\cite{NEURIPS2023_b589d927}, AIR~\cite{DefenseWithout}, DER++AFLC~\cite{AdversarialCLLearner}, and AAOpt~\cite{NEURIPS2025_3714a5dd}. Section~\ref{sec:comparison_methods} describes how these methods use the data available at each stage.

\noindent
\textbf{Main results.} Tables~\ref{tab:Acc1} and~\ref{tab:Acc2} report final accuracy (mean and standard deviation over three runs) after five task sessions. Averaging the clean and four attack accuracies with equal weight, DDRE achieves 79.21\%, 70.80\%, 53.49\%, and 47.80\% on CIFAR-10, CIFAR-100, CUB-200, and ImageNet-R, respectively. These means exceed the highest baseline means by 31.68, 39.45, 11.34, and 6.38 percentage points, computed from the entries in the tables. On CIFAR-10, DDRE maintains 92.68\% clean accuracy and exceeds the highest baseline mean by 0.42, 20.00, 20.94, and 46.84 points on FGSM, PGD, CW, and AutoAttack, respectively. On CIFAR-100, it achieves the highest clean accuracy and leads by 35.49, 40.99, and 51.95 points on PGD, CW, and AutoAttack. DER+++refresh has the highest CIFAR-100 FGSM accuracy.

\begin{figure}[t]
    \centering
\includegraphics[width=1.0\linewidth]{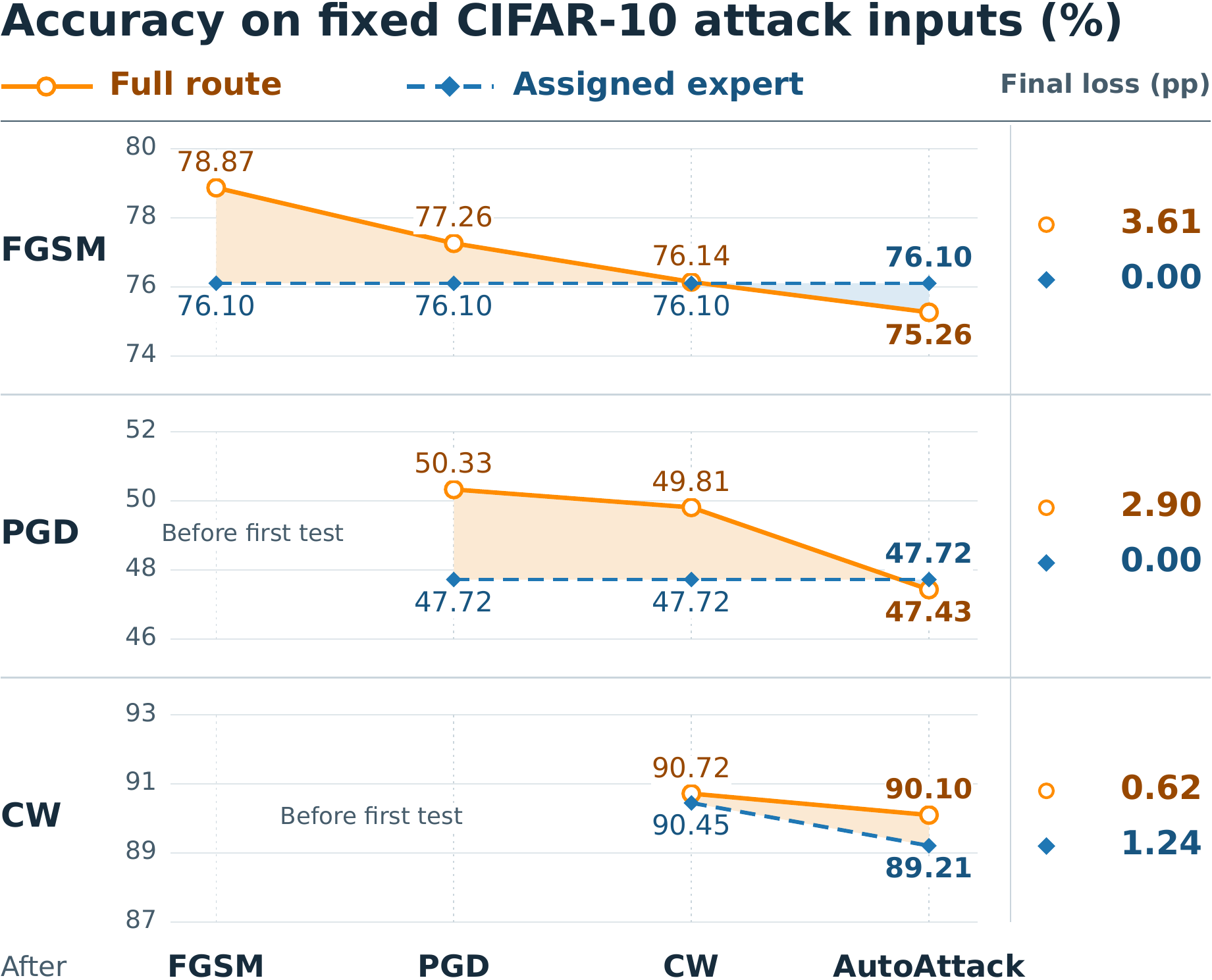}
    \caption{Retention on fixed CIFAR-10 attack inputs at
    $\lambda_{\rm ex}=0.40$. Each curve starts when its attack was learned.
    Circles show mean accuracy with full routing and diamonds show mean
    accuracy with the originally assigned expert over three runs.}
    \label{fig:fixed_attack_retention}
    \vspace{-10pt}
\end{figure}

On CUB-200, AIR has higher FGSM and PGD accuracy. DDRE retains 79.39\% clean accuracy and reaches 74.94\% on transferred AutoAttack examples, compared with 40.11\% and 15.53\% for AIR. On ImageNet-R, DDRE exceeds the highest baseline means by 0.25, 2.51, and 34.27 points on PGD, CW, and transferred AutoAttack, respectively. We also average only clean, FGSM, PGD, and CW to examine the contribution of the transferred AutoAttack column to the ranking. On CUB-200 these four-column means are 48.13\% for DDRE and 47.59\% for DEF, the strongest baseline. On ImageNet-R they are 44.96\% and 45.66\%, respectively. DDRE therefore achieves the highest five-condition mean on all four datasets. 

\noindent\textbf{Retention on fixed attack inputs.}
We followed the CIFAR-10 training protocol of Table~\ref{tab:Acc1} in three independent runs, using the same expansion threshold $\lambda_{\rm ex}=0.40$.
For the FGSM and PGD white-box results in Table~\ref{tab:Acc1}, we regenerated the test inputs against the final DDRE predictor, including its router, after all training was complete.

To measure retention, we saved the held-out perturbed images and their labels at the end of each FGSM, PGD, and CW training stage.
Specifically, the FGSM and PGD images we saved were generated against DDRE at the end of their respective stages, and the CW images were transferred from the ViT classifier.
We therefore evaluated each saved set at its original checkpoint and after every subsequent task, using exactly the same images each time.
At each checkpoint, we measured accuracy in two ways:
The full predictor used Eq.~\eqref{eq:routing} to select an expert for each image without an attack label, as well as the expert originally assigned to that attack by sending all images in the set directly to it.

\begin{figure}[t]
    \centering
    \includegraphics[width=1.0\linewidth]{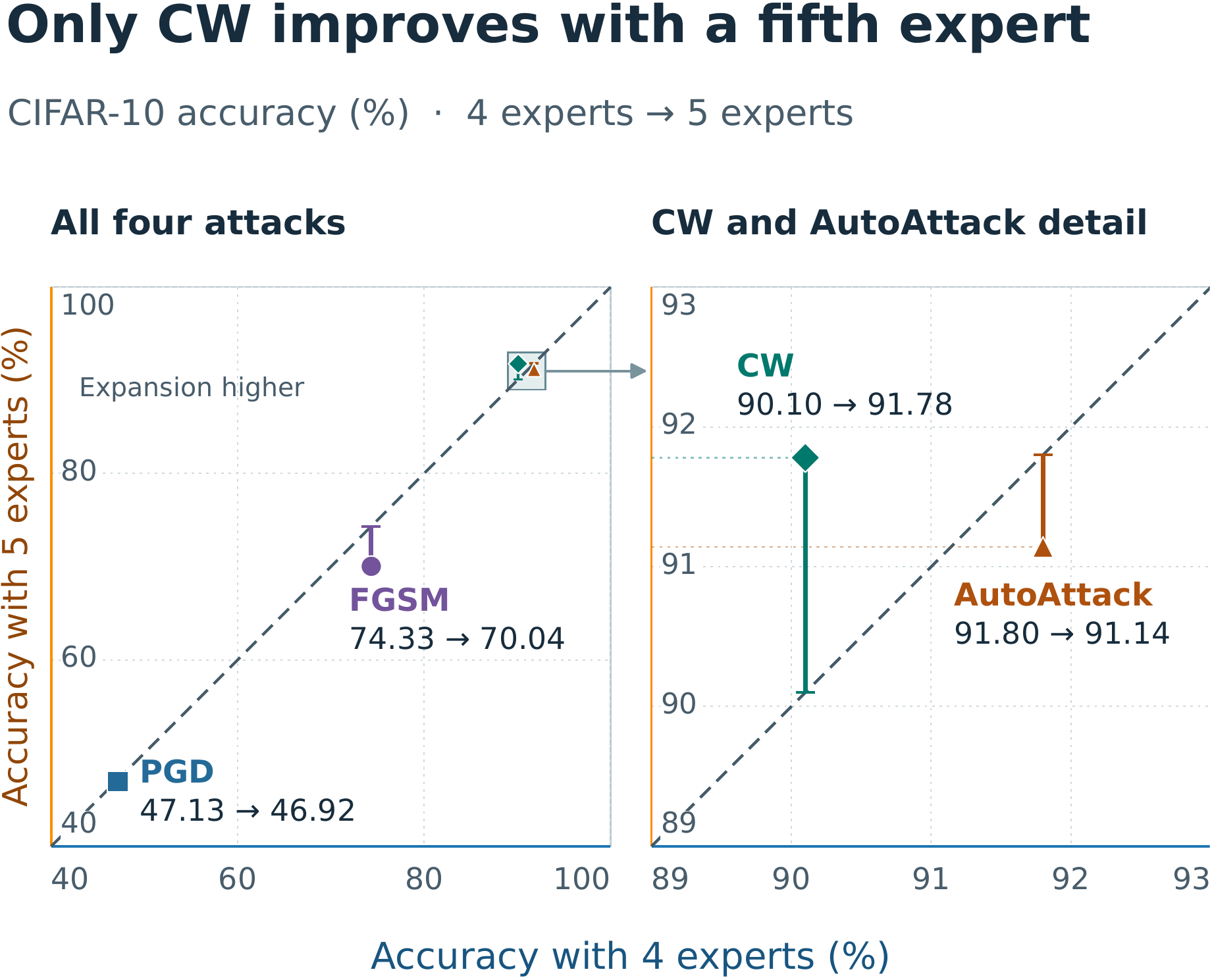}
    \caption{Final CIFAR-10 accuracy after AutoAttack training, averaged
    over three runs with each model's router. Both models start from the
    same four-expert checkpoint after CW training. For each attack,
    the horizontal axis gives accuracy when DDRE reuses the CW expert,
    and the vertical axis gives accuracy when it adds a fifth expert.
    The dashed diagonal marks equal accuracy. The right panel enlarges
    the CW and AutoAttack results.}
    \label{fig:final_stage_expansion}
    \vspace{-10pt}
\end{figure}

Figure~\ref{fig:fixed_attack_retention} shows that the FGSM expert maintained
a mean accuracy of 76.10\% at all four checkpoints, and the PGD expert
maintained 47.72\% at all three checkpoints.
At $\lambda_{\rm ex}=0.40$, DDRE reused the CW expert for AutoAttack.
After that update, its mean accuracy on the original CW inputs was
89.21\%, down 1.24 percentage points from 90.45\%.

With full routing, mean accuracy declined from 78.87\% to 75.26\% on
FGSM, from 50.33\% to 47.43\% on PGD, and from 90.72\% to 90.10\% on CW.
The final routed accuracy on CW matches the corresponding CIFAR-10 entry in
Table~\ref{tab:Acc1}.
Full routing yielded higher mean accuracy in seven of the nine
attack--checkpoint comparisons. At the final checkpoint, it was
0.84 percentage points below the assigned expert on FGSM, 0.29 points
below on PGD, and 0.89 points above on CW.
Thus, the final declines on FGSM and PGD occurred even though their
assigned experts retained their original mean accuracies. For the CW
expert, which was updated during reuse, the measured loss on its
original attack was 1.24 percentage points. As a result, Figure~\ref{fig:fixed_attack_retention} shows that our strategy effectively preserves the knowledge acquired by previously trained experts.

\begin{table}[t]
    \centering\footnotesize
    \caption{Final accuracy (\%) on CIFAR-10 with training and test attacks directed at each method's current predictor.}
    \label{tab:model_targeted}
    \setlength{\tabcolsep}{2pt}
    \begin{tabular*}{\linewidth}{@{\extracolsep{\fill}}lrrrrr@{}}
    \toprule
    Method & Clean & FGSM & PGD & CW & AutoAttack \\
    \midrule
    DER & \textbf{95.12} & 32.48 & 1.63 & 3.27 & 0.34 \\
    DER++ & 94.68 & 34.76 & 2.18 & 4.59 & 0.61 \\
    DER+++refresh & 93.24 & 52.91 & 12.46 & 17.83 & 9.72 \\
    DEF & 88.96 & 49.37 & 22.84 & 28.16 & 18.62 \\
    SEMA & 91.74 & 19.63 & 0.42 & 1.28 & 0.08 \\
    iGAT & 72.68 & 53.74 & 39.62 & 43.18 & 36.47 \\
    AIR & 77.31 & 46.82 & 30.57 & 35.48 & 27.16 \\
    DER++AFLC & 86.42 & 45.39 & 28.74 & 32.66 & 24.72 \\
    AAOpt & 75.84 & 51.26 & 41.38 & 40.62 & 32.91 \\
    PDFK & 94.03 & 33.92 & 2.71 & 5.16 & 0.83 \\
    DDRE & 90.47 & \textbf{58.26} & \textbf{44.73} & \textbf{45.91} & \textbf{37.84} \\
    \bottomrule
    \end{tabular*}
\end{table}


\noindent\textbf{Attacks on the evaluated model.} In a separate CIFAR-10 experiment, all four attacks target each method's own predictor. Training examples are regenerated against the current predictor at each adversarial update, and test examples target the checkpoint after each task. Table~\ref{tab:model_targeted} reports the final results. For DDRE, the hard router in Eq.~\eqref{eq:routing} recomputes its selection for each perturbed input, with the learned parameters and prototypes fixed throughout testing. The backward-pass differentiable approximation (BPDA) uses expert logits weighted by $\operatorname{softmax}_i(-d_i)$ for gradient estimation. DDRE uses the hard distance-and-entropy rule for scoring. FGSM, PGD, and AutoAttack use an $\ell_\infty$ budget of $8/255$, CW uses the $\ell_2$ objective, and AutoAttack uses the standard implementation in \emph{torchattacks}.

DDRE achieves the highest classification accuracy on each of the four attacks in Table~\ref{tab:model_targeted}, with 90.47\% clean accuracy. Its PGD accuracy exceeds AAOpt's by 3.35 points, and its AutoAttack accuracy exceeds iGAT's by 1.37 points. The 91.80\% AutoAttack result in Table~\ref{tab:Acc1} measures transfer from the ViT backbone classifier. The 37.84\% in Table~\ref{tab:model_targeted} measures AutoAttack accuracy on the final routed predictor after training with model-directed attacks.

\noindent\textbf{Expert reuse versus expansion at the final stage.}
Starting from the four-expert CIFAR-10 checkpoint after CW training,
we compared reusing the CW expert for AutoAttack, as in
Table~\ref{tab:Acc1}, with adding a fifth expert for AutoAttack.
We evaluated both final models using their usual routing and report
mean accuracy over three runs.

Adding a fifth expert increased final CW accuracy from 90.10\% to
91.78\%, a gain of 1.68 percentage points. On AutoAttack itself,
accuracy fell from 91.80\% to 91.14\%. Mean final accuracy on the
three earlier attacks (FGSM, PGD, and CW) also fell, from 70.52\%
to 69.58\%. Across all four attacks, the two models differed by
less than one percentage point: 75.84\% with reuse and 74.97\%
with expansion. Thus, under this protocol, reusing the CW expert
achieved slightly higher mean attack accuracy with one fewer expert.

\begin{figure}[t]
    \centering
    \subfloat[ImageNet-R Gains\label{fig:imagenetr_paired_gains}]{%
        \includegraphics[width=0.492\linewidth]{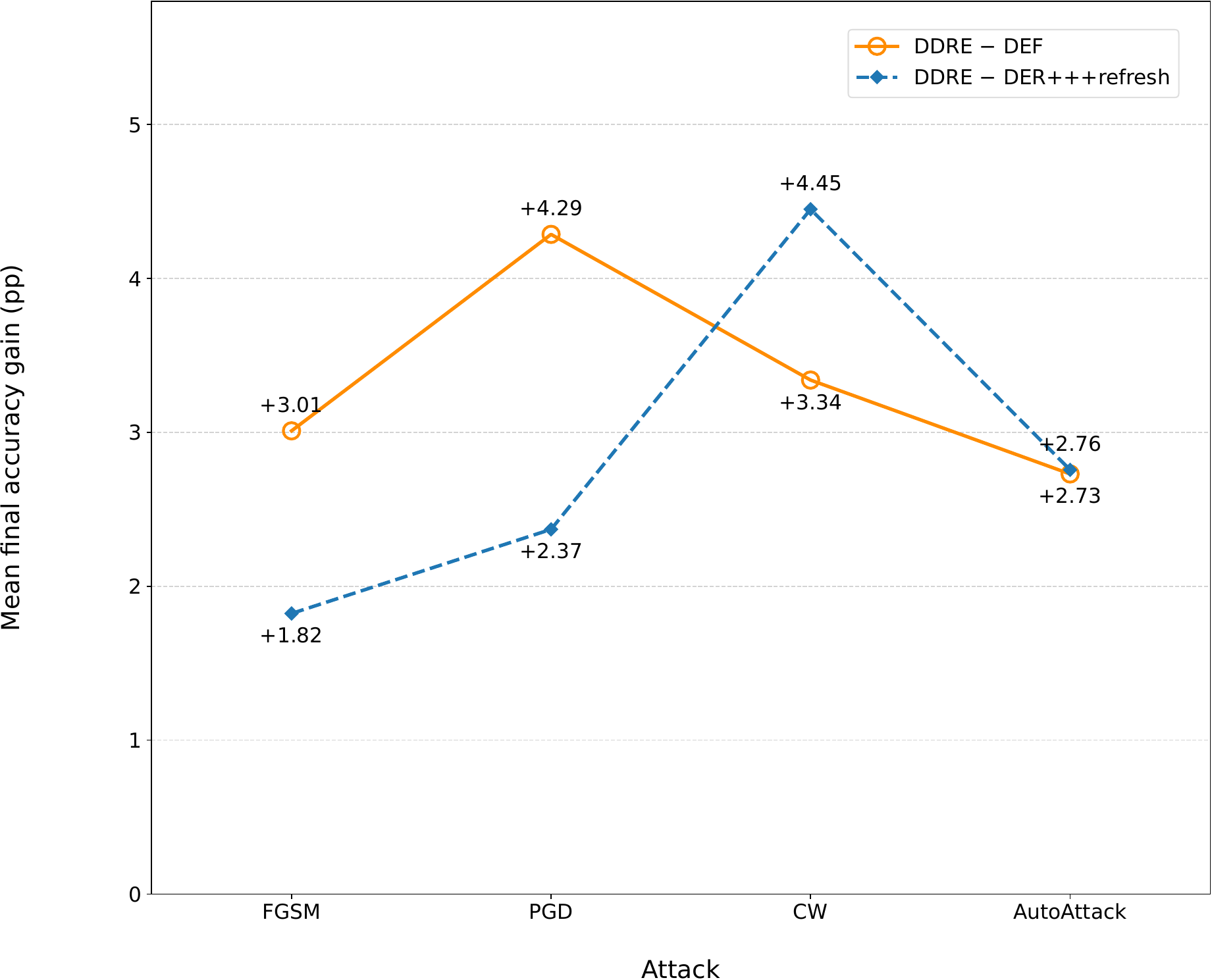}}\hfill%
    \subfloat[CIFAR-10 Gains\label{fig:paired_attack_gains}]{%
        \includegraphics[width=0.492\linewidth]{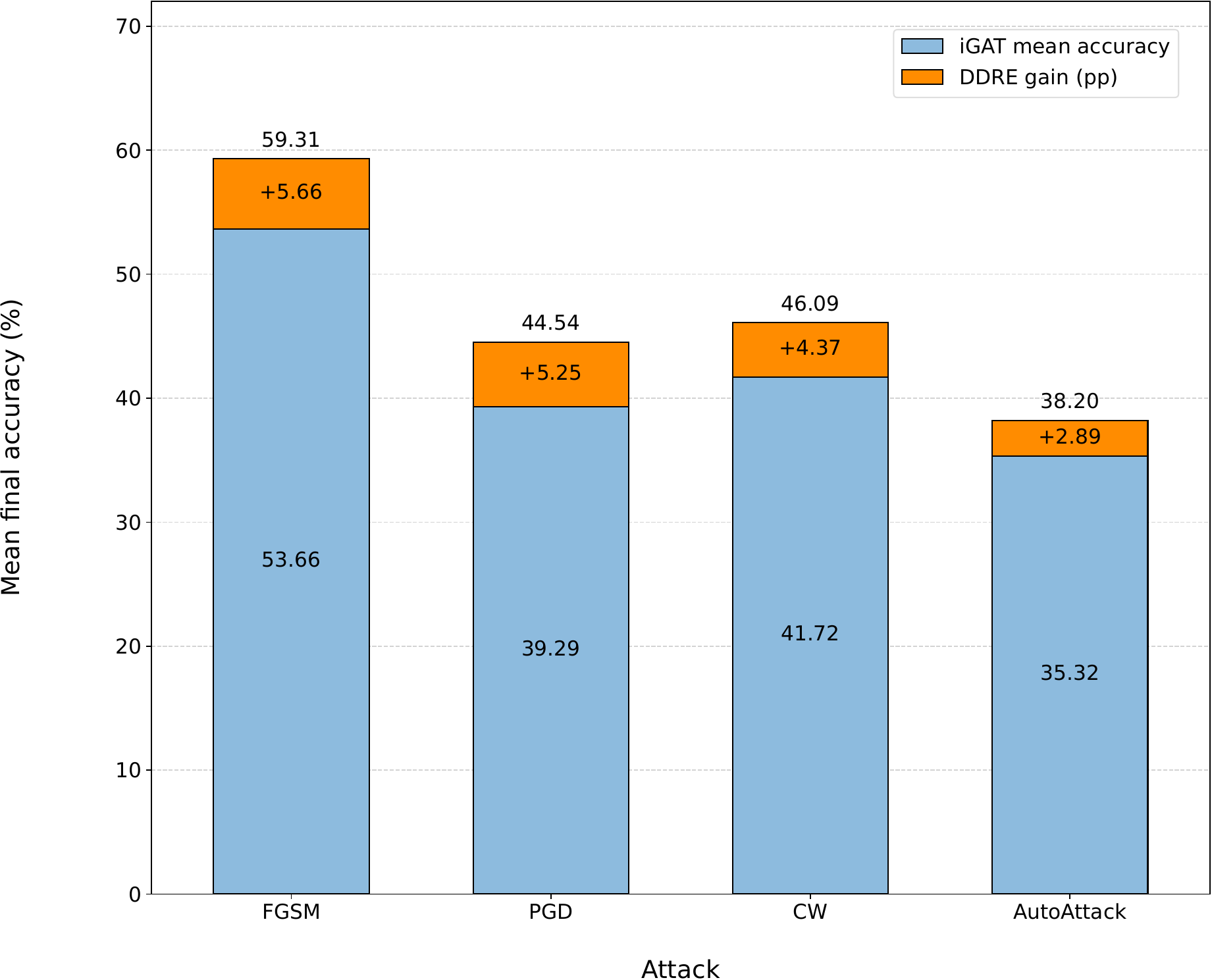}}
    \caption{Final accuracy under model-directed attacks over three paired
    runs. (a) Lines show DDRE's mean gain in percentage points over DEF
    and DER+++refresh on ImageNet-R. (b) On CIFAR-10, the blue segment
    shows iGAT's mean accuracy, the orange segment shows DDRE's mean
    paired gain, and the total height gives DDRE's mean accuracy.}
    \label{fig:paired_gains}
\end{figure}

\noindent\textbf{Gains across three paired runs.}
We applied FGSM, PGD, CW, and AutoAttack to each method's own final
model. For each attack, we subtracted the baseline accuracy from DDRE's
accuracy within each run and averaged the three paired differences
(Fig.~\ref{fig:paired_gains}).

\begin{table}[t]
    \caption{Component ablation on CIFAR-10. The baseline and full-model rows report accuracy (\%). Each intermediate row gives the change in percentage points from adding the indicated component to the preceding variant.}
    \label{tab:ablation}
\centering
\footnotesize
\setlength{\tabcolsep}{2pt}
\begin{tabularx}{\linewidth}{@{}
  >{\hsize=1.90\hsize\linewidth=\hsize\raggedright\arraybackslash}X
  *{4}{>{\hsize=.72\hsize\linewidth=\hsize\centering\arraybackslash}X}
  >{\hsize=1.22\hsize\linewidth=\hsize\centering\arraybackslash}X@{}}
\toprule
\textbf{Module Variants} & \shortstack{\textbf{Clean}\\($\uparrow$)} & \shortstack{\textbf{FGSM}\\($\uparrow$)} & \shortstack{\textbf{PGD}\\($\uparrow$)} & \shortstack{\textbf{CW}\\($\uparrow$)} & \shortstack{\textbf{AutoAttack}\\($\uparrow$)} \\
\midrule
Baseline (DER)  & \textbf{96.50} & 48.44 & 0.06 & 5.18 & 0.00 \\
+ Dynamic Residual Experts & $-26.50$ & $+13.79$ & $+25.12$ & $+58.24$ & $+65.20$ \\
+ MECDO & $+19.88$ & $+8.28$ & $+11.65$ & $+22.14$ & $+20.70$ \\
+ DEIR & $+3.48$ & $+4.20$ & $+4.49$ & $+4.67$ & $+5.75$ \\
\midrule
\textbf{DDRE (Full Model)} & 93.36 & \textbf{74.71} & \textbf{41.32} & \textbf{90.23} & \textbf{91.65} \\
\bottomrule
\end{tabularx}
\vspace{-10pt}
\end{table}

On ImageNet-R, DDRE achieved higher accuracy than both DEF and
DER+++refresh on all four attacks in each of the three runs
(Fig.~\ref{fig:imagenetr_paired_gains}). On AutoAttack, mean accuracy
was 15.10\% for DDRE, 12.37\% for DEF, and 12.34\% for DER+++refresh.
The corresponding mean gains were 2.73 and 2.76 percentage points.
Even in the run with the smallest AutoAttack margins, DDRE led DEF by
1.17 points and DER+++refresh by 1.23 points.

On CIFAR-10, DDRE also outperformed iGAT on all four attacks in each
run (Fig.~\ref{fig:paired_attack_gains}). The mean gains were 5.66 points
on FGSM, 5.25 on PGD, 4.37 on CW, and 2.89 on AutoAttack. On
AutoAttack, the 1.37-point lead reported in Table~\ref{tab:model_targeted}
was followed by leads of 2.77 and 4.52 points in the other two runs.

\subsection{Ablation Studies}
\label{sec:ablations}

\subsubsection{Contributions of the Framework Components}

Table~\ref{tab:ablation} shows how accuracy changes as each component is added on CIFAR-10. Relative to DER, Dynamic Residual Experts raise FGSM, PGD, CW, and AutoAttack accuracy by 13.79, 25.12, 58.24, and 65.20 percentage points, respectively. Clean accuracy falls by 26.50 points. Adding MECDO recovers 19.88 points on clean images and raises accuracy on the same four attacks by 8.28, 11.65, 22.14, and 20.70 points. DEIR adds a further 3.48 points on clean images and 4.20, 4.49, 4.67, and 5.75 points on the four attacks, respectively. Section~\ref{sec:expert_reuse} examines the associated expert allocations.

\subsubsection{Expert Reuse with DEIR}
\label{sec:expert_reuse}

Table~\ref{tab:reuse} illustrates expert reuse on the CIFAR-10 sequence. The BASE variant creates one expert for each incoming task. At $\lambda_{\rm ex}=0.40$, DDRE creates experts for clean data, FGSM, PGD, and CW, then assigns AutoAttack to the CW expert. The resulting model uses four experts for the five tasks.

\begin{table}[t]
    \footnotesize
    \centering
    \caption{Progression of expert counts on CIFAR-10 under the original protocol. DDRE uses $\lambda_{\rm ex}=0.40$. BASE creates an expert for every task.}
    \label{tab:reuse}
    \setlength{\tabcolsep}{2pt}
        \begin{tabular*}{\linewidth}{@{\extracolsep{\fill}}l*{5}{c}@{}}
            \toprule
            \multirow{2}{*}{\textbf{Method}} & 
            \multicolumn{5}{c}{\textbf{Number of Experts}} \\ 
            \cmidrule(lr){2-6} 
            & \textbf{None} $\to$ & \textbf{FGSM} $\to$ & \textbf{PGD} $\to$ & \textbf{CW} $\to$ & \textbf{AutoAttack} \\
            \midrule
            \textbf{BASE} & 1  & 2  & 3  & 4 & 5 \\
            \textbf{DDRE} & 1  & 2  & 3  & 4 & 4 \\
            \bottomrule
        \end{tabular*}
    \vspace{-10pt}
\end{table}

Table~\ref{tab:threshold} shows how the expansion threshold affects the allocation. At $0.10$ the model creates one attack expert and reuses existing capacity for the remaining three attacks and attains 68.72\% mean attack accuracy. At $0.30$ it also creates a CW expert, raising the mean to 75.43\%. Raising the threshold to $0.40$ gives PGD its own expert and raises the mean by a further 0.38 points. Always expanding uses five experts and yields 75.54\%.

Table~\ref{tab:reuse_trace} follows the two reuse decisions at $\lambda_{\rm ex}=0.30$. Reusing the FGSM expert for PGD changes its FGSM accuracy from 75.18\% to 74.87\%. It ends the sequence at 74.87\%, 0.31 points below its accuracy at creation. The CW expert scores 90.23\% on CW when created and 89.36\% after reuse for AutoAttack, a decrease of 0.87 points. Reuse on two of four attack tasks reduces the final expert count from five to three. The cumulative parameter count includes each distinct parameter once when it is first trained and excludes the always-frozen backbone. It reaches 3.30K for DDRE and 11.50K for SEMA, a reduction of 71.3\%.

\subsubsection{Choice of Feature Regularizer}

Table~\ref{tab:distance} compares three feature regularizers for the expert pairs. HSIC gives higher accuracy than MMD and the cosine-based alternative on all four attack tasks. Compared with the better alternative for each task, the margins are 4.47, 14.24, 0.97, and 3.44 percentage points for FGSM, PGD, CW, and AutoAttack, respectively. Cosine gives the highest clean accuracy, at 93.32\%.

\subsection{Experimental Settings and Evaluation Metrics}

The following settings specify how we train the models and compute the reported measures of accuracy, forgetting, and feature separation.

\subsubsection{Evaluation Metrics}
\label{sec:evaluation_metrics}

\begin{table}[t]
    \centering\footnotesize
    \caption{CIFAR-10 expansion thresholds under the original protocol. Counts run from clean through AutoAttack. Create and reuse totals cover the four attack stages. Missed counts indicate how many of the FGSM and CW stages received no new expert. The final column is the mean accuracy over four attacks (\%).}
    \label{tab:threshold}
    \setlength{\tabcolsep}{2pt}
    \begin{tabular*}{\linewidth}{@{\extracolsep{\fill}}clrrrr@{}}
    \toprule
    $\lambda_{\rm ex}$ & Experts by stage & Create & Reuse & Missed & Mean \\
    \midrule
    0.10 & 1, 2, 2, 2, 2 & 1 & 3 & 1/2 & 68.72 \\
    0.30 & 1, 2, 2, 3, 3 & 2 & 2 & 0/2 & 75.43 \\
    0.40 & 1, 2, 3, 4, 4 & 3 & 1 & 0/2 & 75.81 \\
    0.49 & 1, 2, 3, 4, 5 & 4 & 0 & 0/2 & 75.66 \\
    1.00 & 1, 2, 3, 4, 5 & 4 & 0 & 0/2 & 75.54 \\
    \bottomrule
    \end{tabular*}
    \vspace{-10pt}
\end{table}

\noindent \textbf{Forgetting rate.} To quantify catastrophic forgetting in our continual adversarial defense framework, we adopt a task-specific forgetting rate metric that measures performance degradation on previously learned tasks. Let $A_{i,j}$ denote the test accuracy on task $\mathcal{T}_i$ after training up to task $\mathcal{T}_j$, where $i \leq j$. Following the problem definition in Section~\ref{sec:problem_formulation}, $\mathcal{T}_1$ corresponds to clean data, while $\mathcal{T}_j$ (for $j \geq 2$) corresponds to the attack domain induced by $\mathcal A_j$.

For each task $\mathcal{T}_i$, we define its forgetting rate after training subsequent tasks as the relative decrease in accuracy compared to its accuracy immediately after its initial training. Formally, the forgetting rate $FR_i^{(j)}$ of task $\mathcal{T}_i$ after training up to task $\mathcal{T}_j$ (where $j \geq i$) is computed as:
\begin{equation}
FR_i^{(j)} = \frac{A_{i,i} - A_{i,j}}{A_{i,i}} \times 100\%,
\end{equation}
where $A_{i,i}>0$. Positive values denote a loss in accuracy relative to the checkpoint at which the task was first learned. Negative values denote a gain.

For CIFAR-10, Fig.~\ref{fig:ForgetRate} reports $FR_1^{(j)}$ on clean images through all four attack stages.

\noindent \textbf{Adversarial accuracy.} Let $A_{i,j}$ denote accuracy on task $\mathcal T_i$ after training through task $\mathcal T_j$, as above. Task $\mathcal T_1$ contains clean images. The attack mean after stage $j$ gives equal weight to the $j-1$ attack tasks already seen,
\begin{equation}
\overline{A}_{\text{adv}}^{(j)} = \frac{1}{j-1} \sum\nolimits_{i=2}^{j} A_{i,j},
\end{equation}
for $j \geq 2$. Table~\ref{tab:threshold} reports this attack mean at the fifth checkpoint.

\begin{table}[t]
    \centering\footnotesize
    \caption{CIFAR-10 allocation and retention under the original protocol at $\lambda_{\rm ex}=0.30$. Cumulative parameter counts are in thousands. The last two rows give each reused expert's accuracy (\%) on its original attack. Dashes mark stages before the expert was created.}
    \label{tab:reuse_trace}
    \setlength{\tabcolsep}{2pt}
    \begin{tabular*}{\linewidth}{@{\extracolsep{\fill}}lccccc@{}}
    \toprule
    Training stage & Clean & FGSM & PGD & CW & AA \\
    \midrule
    Action & Create & Create & Reuse & Create & Reuse \\
    Assigned expert & Clean & FGSM & FGSM & CW & CW \\
    Experts & 1 & 2 & 2 & 3 & 3 \\
    Cumulative reuses & 0 & 0 & 1 & 1 & 2 \\
    \midrule
    DDRE (K) & 1.10 & 2.20 & 2.20 & 3.30 & 3.30 \\
    SEMA (K) & 2.30 & 4.60 & 6.90 & 9.20 & 11.50 \\
    \midrule
    FGSM expert on FGSM & -- & 75.18 & 74.87 & 74.87 & 74.87 \\
    CW expert on CW & -- & -- & -- & 90.23 & 89.36 \\
    \bottomrule
    \end{tabular*}
    \vspace{-10pt}
\end{table}

\noindent \textbf{Silhouette Score.} To quantitatively assess the quality of the learned feature representations in terms of within-group compactness and between-group separation, we adopt the Silhouette Score~\cite{rousseeuw1987silhouettes}. For a dataset with $n$ samples partitioned into $k$ clusters, the silhouette coefficient of a sample $i$ assigned to cluster $C_I$ is defined as:
\begin{equation}
s(i) = \frac{b(i) - a(i)}{\max\{a(i), b(i)\}},
\end{equation}
where $a(i) = \frac{1}{|C_I| - 1} \sum_{j \in C_I, j \neq i} d(i, j)$ is the mean intra-cluster distance (the average dissimilarity between $i$ and all other samples in the same cluster), and $b(i) = \min_{J \neq I} \frac{1}{|C_J|} \sum_{j \in C_J} d(i, j)$ is the mean nearest-cluster distance (the lowest average dissimilarity between $i$ and all samples of any other cluster). The distance $d(i, j)$ is typically taken as the Euclidean distance in the feature space. The overall Silhouette Score $\overline{s}$ is the arithmetic mean of $s(i)$ over all $n$ samples:
\begin{equation}
\overline{s} = \frac{1}{n} \sum\nolimits_{i=1}^{n} s(i).
\end{equation}
The silhouette score ranges from $-1$ to $1$. A positive value of $s(i)$ means that sample $i$ is closer on average to members of its own cluster than to those of its nearest other cluster. A negative value reverses this ordering.

\subsubsection{Backbone}

\noindent \textbf{Pretrained Vision Transformer.}
We use a pretrained ViT-Base with $16\times16$ patches and publicly available weights from Hugging Face. The backbone remains frozen during expert adaptation.

\begin{table*}[!t]
\centering
\caption{Basic information and transformations for datasets.}
\label{tab:dataset_transformations}
\footnotesize
\setlength{\tabcolsep}{5pt}
\begin{tabularx}{\linewidth}{@{}
  >{\hsize=.76\hsize\linewidth=\hsize\centering\arraybackslash}X
  >{\hsize=.80\hsize\linewidth=\hsize\centering\arraybackslash}X
  >{\hsize=.59\hsize\linewidth=\hsize\centering\arraybackslash}X
  >{\hsize=1.85\hsize\linewidth=\hsize\raggedright\arraybackslash}X@{}}
\toprule
\textbf{Dataset} &
  \textbf{Resize target} &
  \textbf{Phase} &
  \textbf{Resizing \& Cropping} \\ \midrule
\multirow{2}{*}{\centering CIFAR-10} & \multirow{2}{*}{\centering None} & Training & Random crop (padding 4), Horizontal Flip \\
 & & Testing & No resizing or cropping \\ \midrule
\multirow{2}{*}{\centering CIFAR-100} & \multirow{2}{*}{\centering $224\times224$} & Training & Resize to 224x224, Random crop (padding 28), Horizontal Flip \\
 & & Testing & Resize to 224x224 \\ \midrule
\multirow{2}{*}{\centering CUB-200} & \multirow{2}{*}{\centering $224\times224$} & Training & Resize to 224x224, Center crop, Horizontal Flip \\
 & & Testing & Resize to 224x224, Center crop \\ \midrule
\multirow{2}{*}{\centering ImageNet-R} & \multirow{2}{*}{\centering $224\times224$} & Training & Resize to 224x224, Random crop (padding 28), Horizontal Flip \\
 & & Testing & Resize to 224x224 \\ \bottomrule
\end{tabularx}
\vspace{-10pt}
\end{table*}

\subsubsection{Training Configuration}

The batch size is 32. Baselines that replay stored examples have a buffer capacity of 500. DDRE retains the expert prototypes and stores no earlier images. AIR uses dataset-specific noise augmentation on clean training samples. We apply SEMA's adapter expansion to the sequence of attack domains, which share their class labels. The iGAT ensemble and the classifier paired with AAOpt also learn these domains sequentially. For AAOpt, the classifier uses DER replay and purification takes place at test time.

\subsubsection{Hyperparameters}
\label{sec:ddre_hyperparameters}

We gave equal priority to new-task accuracy and retention when choosing regularization and optimization settings. For bounded parameters, we used bisection to narrow the search interval and selected among the evaluated candidates.

\noindent\textbf{DDRE.} The fixed-weight MECDO objective uses $\lambda=0.08$ in Eq.~\eqref{eq:joint_loss}. For SRAW, the instantaneous sigmoid gate in Eq.~\eqref{eq:sraw_gate} equals $0.5$ when the stabilized loss ratio $r_t=\mathcal{L}_r/(\mathcal{L}_{\rm CE}+\epsilon)$ equals $\beta=3.0$. We use sharpness $\alpha=10$ and smooth the gate across mini-batches with EMA momentum $\rho=0.95$ (Eq.~\eqref{eq:sraw_ema}). For DEIR, the four-expert CIFAR-10 trajectory uses $\lambda_{\rm ex}=0.40$ and the three-expert reuse study uses $0.30$. At inference, $\lambda_u=0.5$ weights predictive entropy relative to feature distance in Eq.~\eqref{eq:routing}.

\begin{table}[t]
    \footnotesize
    \centering
    \caption{Classification accuracy (\%) on CIFAR-10 with different feature regularizers.}
\label{tab:distance}
    \setlength{\tabcolsep}{2pt}
        \begin{tabular*}{\linewidth}{@{\extracolsep{\fill}}l*{5}{c}@{}}
            \toprule
            \multirow{2}{*}{\textbf{Method}} & 
            \multicolumn{5}{c}{\textbf{Classification accuracy (\%)}} \\
            \cmidrule(lr){2-6} 
            & \textbf{None} $\to$ & \textbf{FGSM} $\to$ & \textbf{PGD} $\to$ & \textbf{CW} $\to$ & \textbf{AutoAttack} \\
            \midrule
            \textbf{MMD} & 92.34  & 71.14  & 30.94  & 91.04 & 85.02 \\
            \textbf{COS} &\textbf{93.32}  & 64.70  & 23.36  & 90.08 & 79.52 \\
            \textbf{HSIC} & 92.45  &\textbf{75.61}  &\textbf{45.18}  &\textbf{92.01} &\textbf{88.46} \\
            \bottomrule
        \end{tabular*}
\end{table}

\noindent\textbf{Comparison methods.} For DER and DER++, we set $\alpha$ to 0.3 and 0.5 respectively, and set $\beta$ to 1.0 for DER++.

For DEF, we use $\alpha = 0.5$. For iGAT, we adopt the ensemble adversarial defense framework with $N = 4$ base classifiers under the soft distributing rule. We configure the global adversarial loss weight as $\gamma = 5.0$ and the misclassification regularization weight as $\eta = 10.0$, consistent with the settings recommended for the ADP, CLDL, and DVERGE ensembles in the original paper. Adversarial training is performed via PGD with $5$ steps at a step size of $2.0$.

For AIR, we set $\lambda_{\text{SD}}=3.0$, $\lambda_{\text{Reg}}=2.0$, $\alpha_{\min}=0.2$, and $\alpha_{\max}=0.5$. For AAOpt, the DER component uses $\alpha=0.3$. Its purification mechanism uses $\lambda=0.5$ to weight the pretrained diffusion prior and the learned perturbation model, following the BPDA-EOT setting in the original work. For PDFK, we set the spatial perturbation coefficient to $0.5$ and the temporal consistency coefficient to $1.0$, corresponding to $\eta_p$ and $\eta_c$ of the original framework. The EMA decay rate is fixed at $0.999$. The structured perturbation mechanism adopts an initial noise scale of $0.01$ and a perturbation step size of $0.05$, with a single perturbation iteration per update. For the remaining methods, we use the hyperparameters recommended by their authors.

\subsubsection{Datasets and Preprocessing}

Table~\ref{tab:dataset_division} gives the class counts for the five tasks. The clean and attack tasks share the same classes within each dataset.

Table~\ref{tab:dataset_transformations} lists the image transformations. CIFAR-10 test images undergo no resizing or cropping. The other three test pipelines resize images to $224\times224$.

\subsubsection{Computing Environment}

All experiments were conducted on a standardized hardware platform running Ubuntu 22.04.2 LTS, featuring an Intel Xeon E5-2678 v3 CPU (2.50 GHz) and 256 GB RAM. Computations were accelerated using a single NVIDIA RTX 3090 GPU.

\subsection{Computational Efficiency}

\subsubsection{Trainable Parameters}

Figure~\ref{fig:para} compares the number of parameters trained on the current CIFAR-10 task. Nine baselines update approximately 85.8 million parameters each. SEMA updates about 2.3K adapter parameters. DDRE freezes its clean expert after the first task and updates the selected residual expert on subsequent tasks.

DDRE trains approximately 1.1K expert parameters on the current task. This per-task count includes weights updated again when an expert is reused. The cumulative counts reported in the reuse study count each distinct parameter once and exclude the frozen backbone. These results demonstrate the parameter efficiency of our method under the same experimental settings.

\subsubsection{Training Time}

\begin{figure}[t]
    \centering
    \subfloat[Trainable parameters\label{fig:para}]{%
        \includegraphics[trim=0bp -3.5bp -8.6bp 0bp,width=0.492\linewidth]{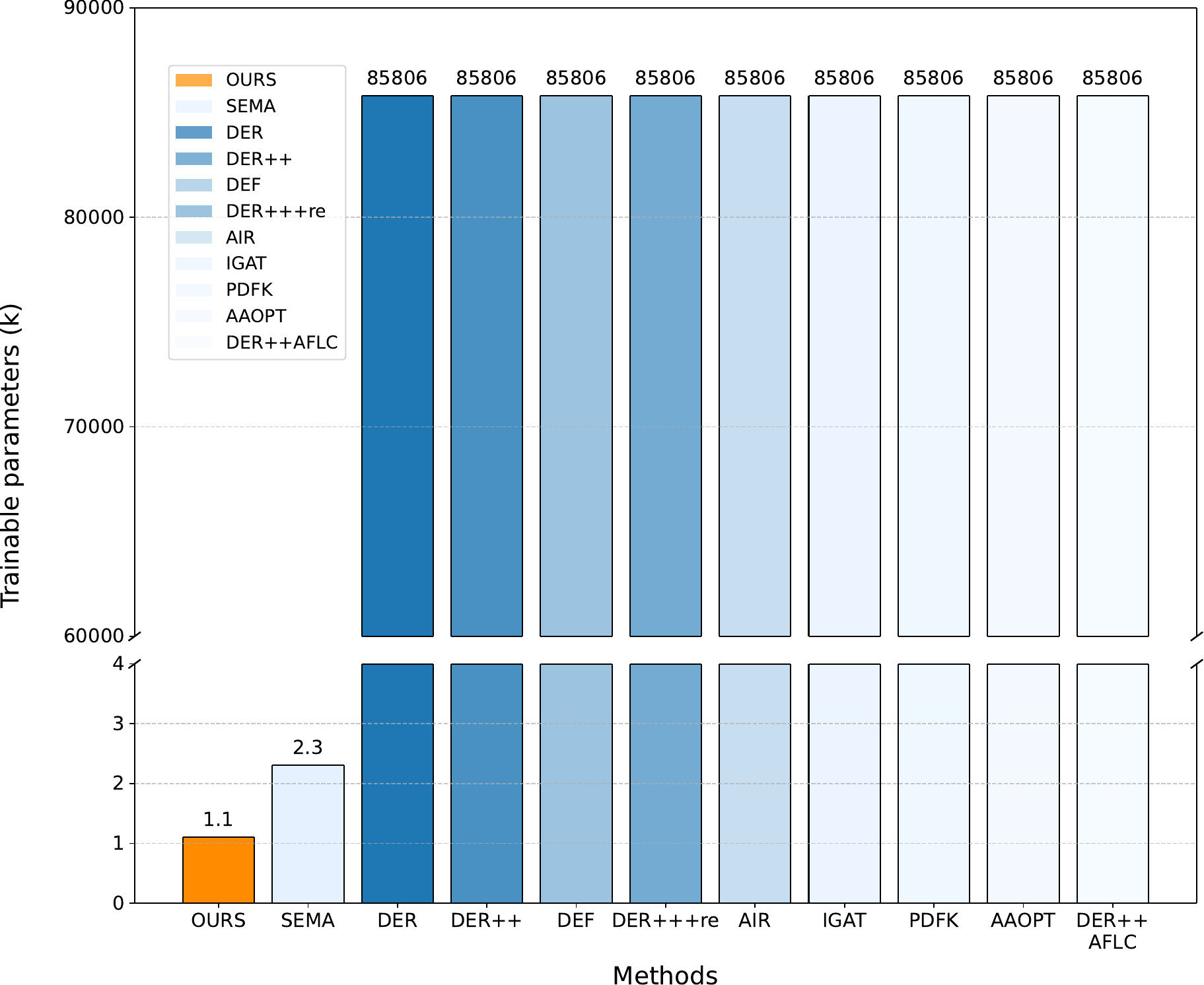}}\hfill
    \subfloat[Total training time\label{fig:time}]{%
        \includegraphics[trim=0bp 0bp 0bp -5.2bp,width=0.492\linewidth]{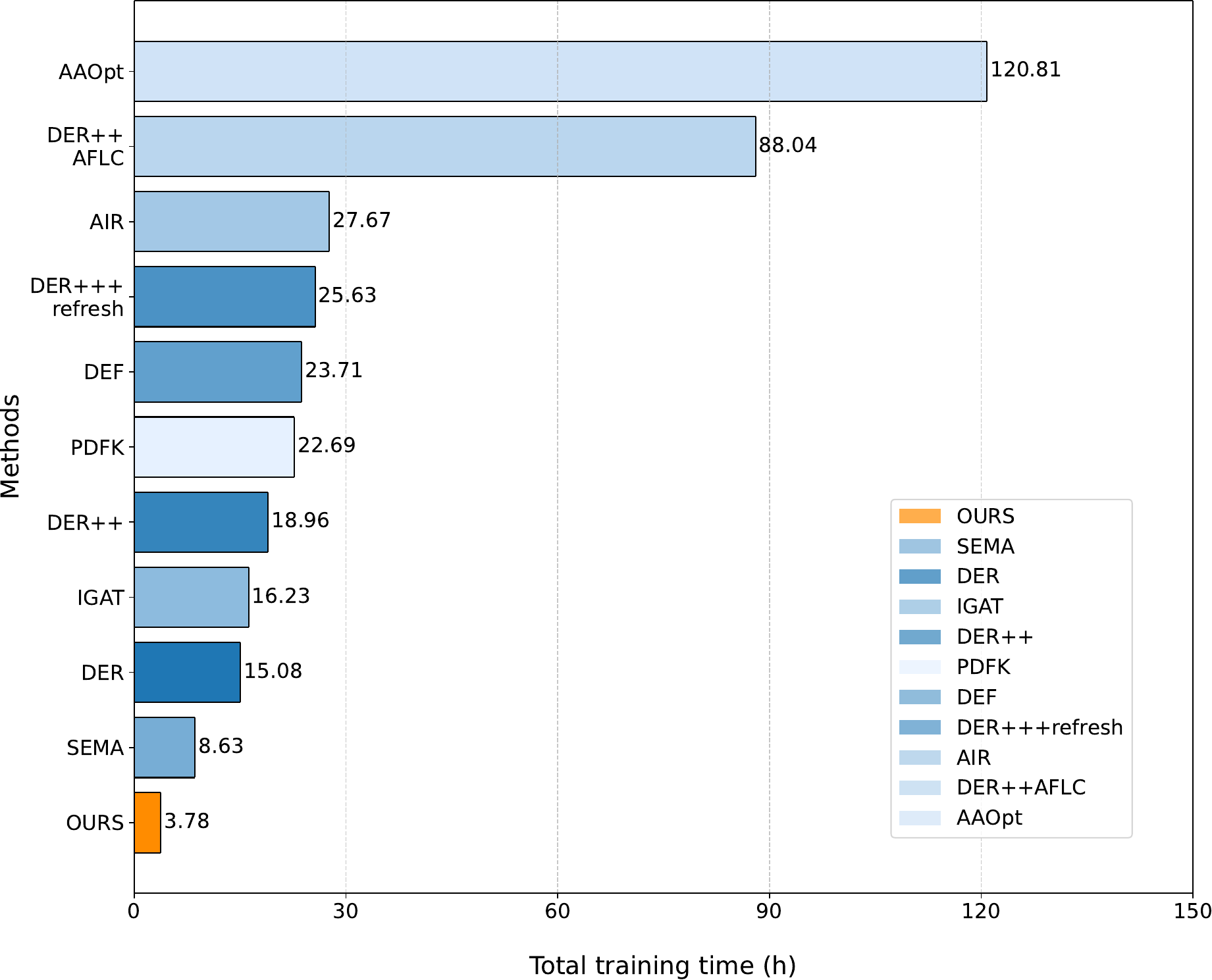}}
    \caption{Parameters trained on the current task and total training time for the five-task CIFAR-10 sequence.}
    \label{fig:computionalcost}
    \vspace{-10pt}
\end{figure}

Figure~\ref{fig:time} reports training time for one run of the five-task CIFAR-10 sequence on a single RTX 3090. DDRE completes the sequence in 3.78\,h, the shortest time among the eleven methods. SEMA takes 8.63\,h and DER takes 15.08\,h, giving DDRE time savings of 4.85\,h and 11.30\,h, respectively. The two longest runs are DER++AFLC (88.04\,h) and AAOpt (120.81\,h). Our model therefore achieved the shortest training time, completing the task sequence in less than half the time required by the fastest baseline.

\subsection{Comparison Methods}
\label{sec:comparison_methods}

The baselines in Section~\ref{sec:main_results} differ in where they adapt to new data. Some expand the model or replay earlier examples during training, while others combine classifiers or purify the input at inference.

\subsubsection{Adaptive Architectures and Continual Adversarial Defense}

SEMA~\cite{wang2025self} decides whether to reuse or add adapter modules from distribution shifts at individual representation layers. Each module pairs a functional adapter with a representation descriptor (RD). The adapter transforms features from the pretrained model, and the descriptor learns to recognize the feature distribution observed at that layer. At a given layer, SEMA adds a module when all existing RDs flag the incoming distribution as novel. Previously trained adapters stay frozen. A separate, expandable router learns the weights used to combine the adapter outputs. This layer-wise allocation allows a new task to reuse adapters at some layers and add capacity at others.

AIR~\cite{DefenseWithout} uses self-distillation and pseudo-replay for continual adversarial defense. Isotropic replay encourages consistent predictions in a neighborhood of the incoming data. Anisotropic replay constructs mixed samples, extending the region over which the current model learns from the previous model's predictions. Both forms of replay use the current data and require no stored images from earlier attacks. Alongside the pseudo-replay terms, AIR applies a consistency penalty between the old and current models during adaptation to a new attack.

DER++AFLC combines DER++ replay with the logit calibration proposed for adversarial continual learning in~\cite{AdversarialCLLearner}. In the original class-incremental setting, AFLC calibrates past and current class logits separately to control how current and replayed adversarial examples contribute to the update. In particular, the calibration is designed to reduce the suppression of past classes when fitting current-task examples. Its future prior assigns future classes a calibration value derived from the past and current classes.

\subsubsection{Replay and Knowledge Retention}

DER~\cite{DarkCL} stores examples and their logits at the time they enter the replay buffer. Matching these logits on later updates encourages consistency with earlier predictions. The replay rule does not require task boundaries or a test-time task label.

DER++~\cite{DarkCL} extends Dark Experience Replay (DER) by incorporating ground-truth labels alongside stored logits. Its replay objective combines cross-entropy on the labels with a squared-error penalty on the logits, so each replayed example provides both a class target and a record of the earlier prediction.

DEF is the adversarial replay variant of DER~\cite{DarkCL} used in our comparison. It uses FGSM examples during training and replay and penalizes the mean squared difference between clean and adversarial outputs.

\begin{table}[t]
\centering
\caption{Detailed dataset division.}
\label{tab:dataset_division}
\footnotesize
\begin{tabularx}{\linewidth}{@{}
  *{2}{>{\centering\arraybackslash}X}
  >{\hsize=.75\hsize\linewidth=\hsize\centering\arraybackslash}X
  >{\hsize=1.25\hsize\linewidth=\hsize\centering\arraybackslash}X@{}}
\toprule
\textbf{Dataset} &
  \textbf{Class Number} &
  \textbf{Phase} &
  \textbf{Division} \\ \midrule
\multirow{2}{*}{\centering CIFAR-10} & \multirow{2}{*}{\centering $10$} & Training & 5 tasks, 10 classes per task \\
 & & Testing & 5 tasks, 10 classes per task \\ \midrule
\multirow{2}{*}{\centering CIFAR-100} & \multirow{2}{*}{\centering $100$} & Training & 5 tasks, 100 classes per task \\
 & & Testing & 5 tasks, 100 classes per task \\ \midrule
\multirow{2}{*}{\centering CUB-200} & \multirow{2}{*}{\centering $200$} & Training & 5 tasks, 200 classes per task \\
 & & Testing & 5 tasks, 200 classes per task \\ \midrule
\multirow{2}{*}{\centering ImageNet-R} & \multirow{2}{*}{\centering $200$} & Training & 5 tasks, 200 classes per task \\
 & & Testing & 5 tasks, 200 classes per task \\ \bottomrule
\end{tabularx}
\end{table}

DER+++refresh~\cite{DER++ADV} adds an unlearning and relearning step to the DER++ replay objective. The refresh step perturbs the model parameters before the replay update. Our adversarial training configuration uses FGSM examples during training and replay.

PDFK \cite{zhou2026perturbing} addresses knowledge fragility in online continual learning~(OCL), whereby correctly acquired instances are abruptly forgotten within a few gradient steps following minor parameter updates. The authors associate this fragility with two properties of online updates. In their experiments, fragile samples were sensitive to small parameter changes in regions of high loss curvature. Rapid fluctuations during online updates were also associated with changes in predictions on previously correct samples. PDFK maintains an exponential moving average~(EMA) of model parameters as a teacher for replay samples. It also perturbs the current parameters and encourages consistent predictions between the perturbed and unperturbed models on correctly classified buffer examples.

\subsubsection{Ensemble Defense and Adversarial Purification}

iGAT~\cite{NEURIPS2023_b589d927} trains an ensemble of classifiers for adversarial defense. Its analysis identifies conditions under which an ensemble of two multilayer perceptrons has lower empirical 0--1 loss than an individual classifier on a constructed set of ambiguous pairs. The training procedure distributes examples that challenge the ensemble among its members according to their predicted probabilities for the true class. This allocation favors members that already assign the example a higher true-class probability. The hard assignment selects the highest-scoring member. The soft assignment used in our experiments samples a member according to its rank. When the ensemble misclassifies an example, a second term penalizes the highest erroneous class score across its members. The distribution rule and the penalty enter the ensemble objective as separate terms.

AAOpt~\cite{NEURIPS2025_3714a5dd} formulates test-time adversarial purification as maximum a posteriori~(MAP) estimation using a pretrained diffusion prior and a learned perturbation model. The latter is trained on residuals $\gamma=x_{\rm clean}-x_{\rm adv}$ to model the perturbation likelihood. A separate score network models the clean-image prior. Given an input $\hat{x}$, AAOpt iteratively refines the image estimate using scores from both models. The prior favors images consistent with the training distribution, and the likelihood accounts for the difference between the estimate and the observed input. The refinement step uses the outputs of both score networks with their gradients stopped. The classifier then acts on the purified image.

\subsection{Feature Representations}

\begin{figure}[t]
    \centering
    \subfloat[AIR, Task~1]{%
        \includegraphics[width=0.492\linewidth]{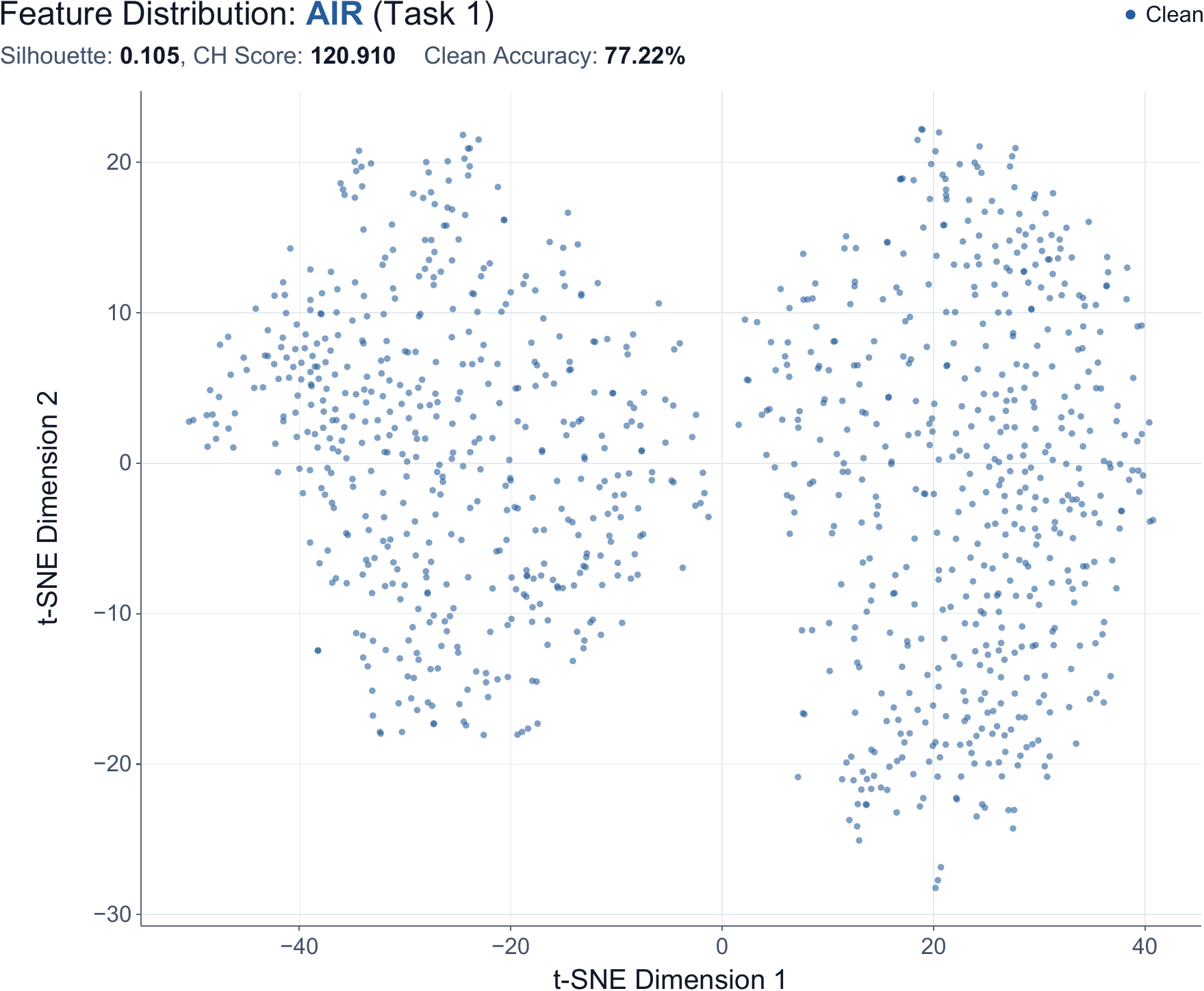}}\hfill
    \subfloat[DDRE, Task~1]{%
        \includegraphics[width=0.492\linewidth]{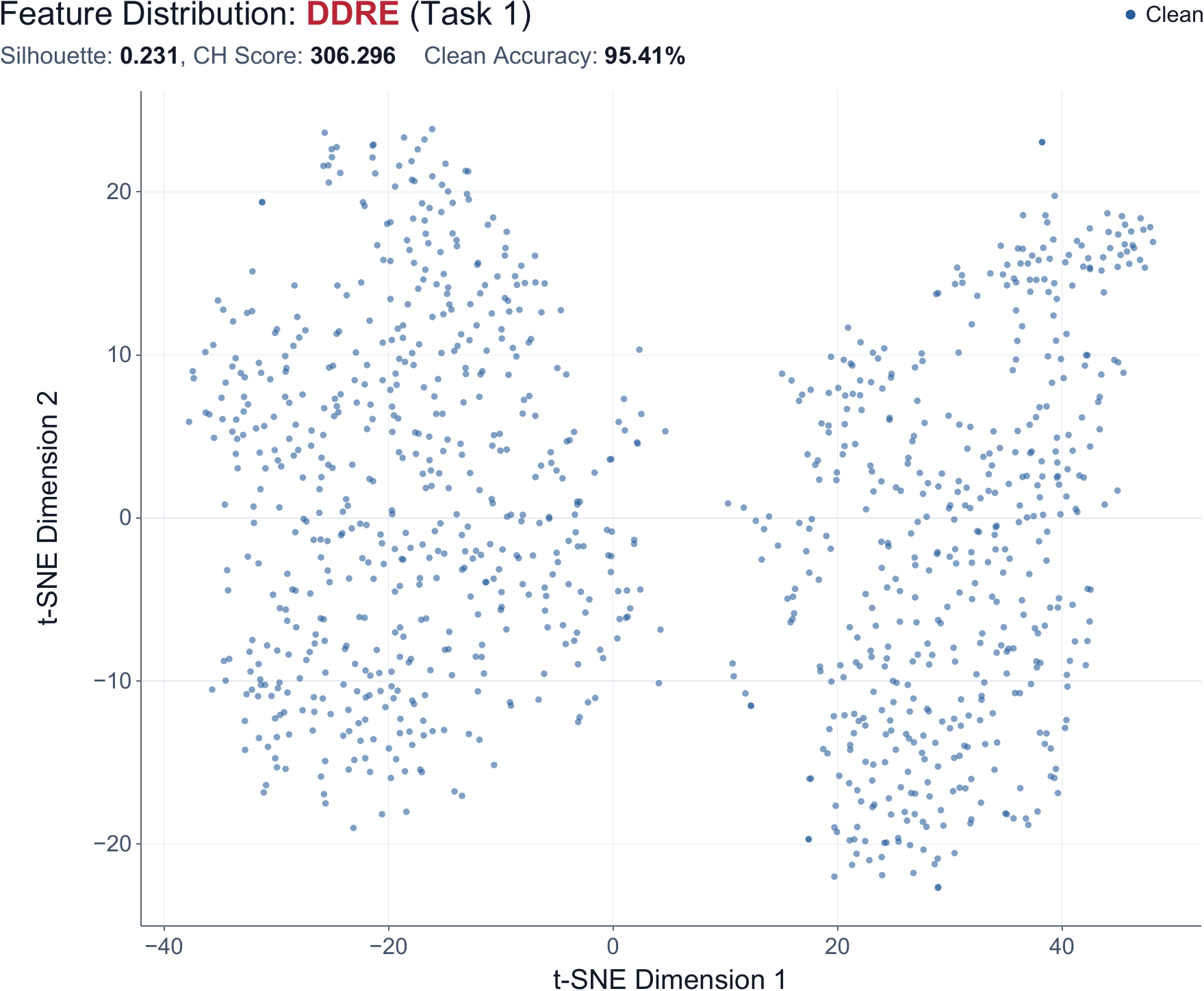}}
    \par\smallskip
    \subfloat[AIR, Task~5]{%
        \includegraphics[width=0.492\linewidth]{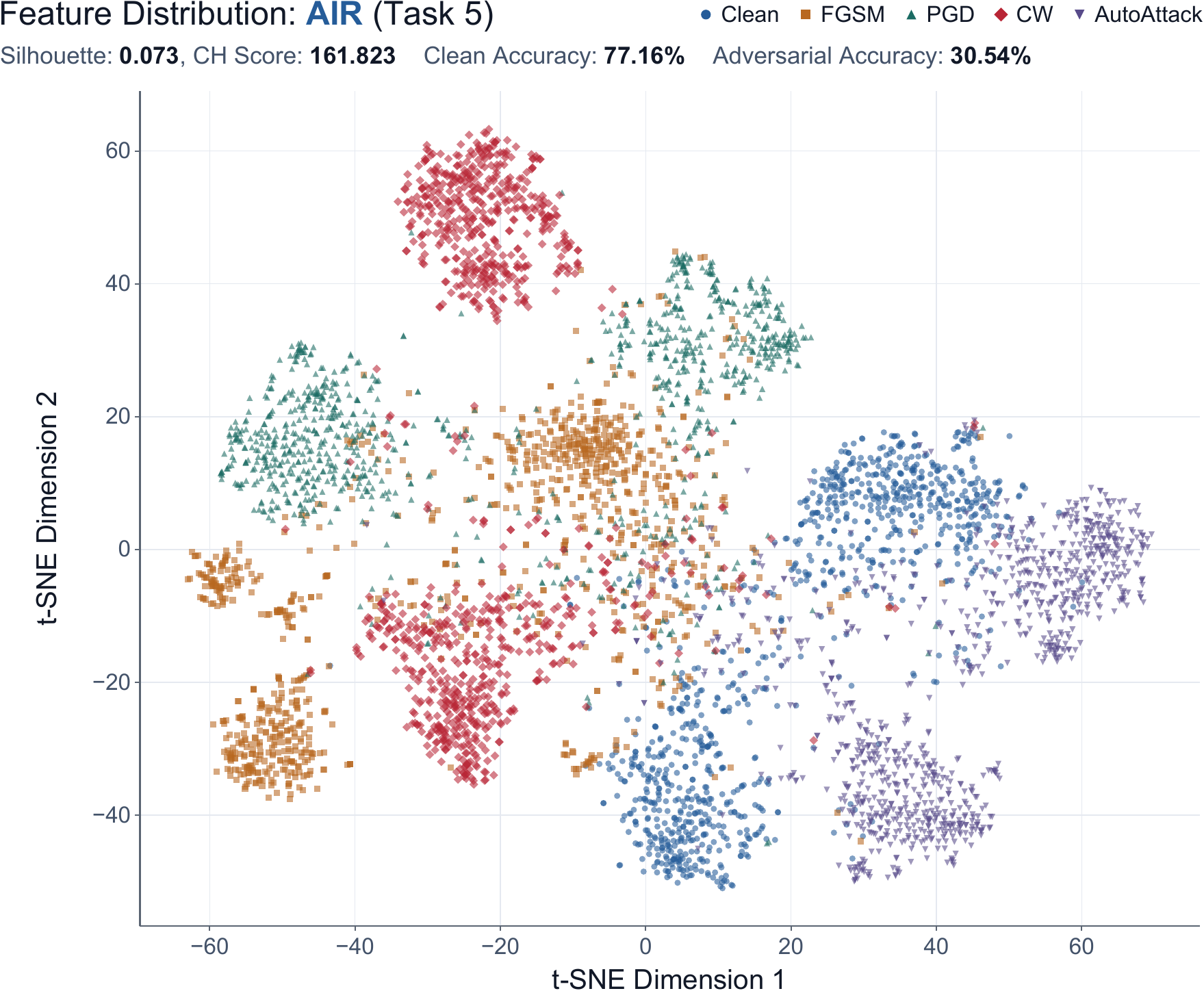}}\hfill
    \subfloat[DDRE, Task~5]{%
        \includegraphics[width=0.492\linewidth]{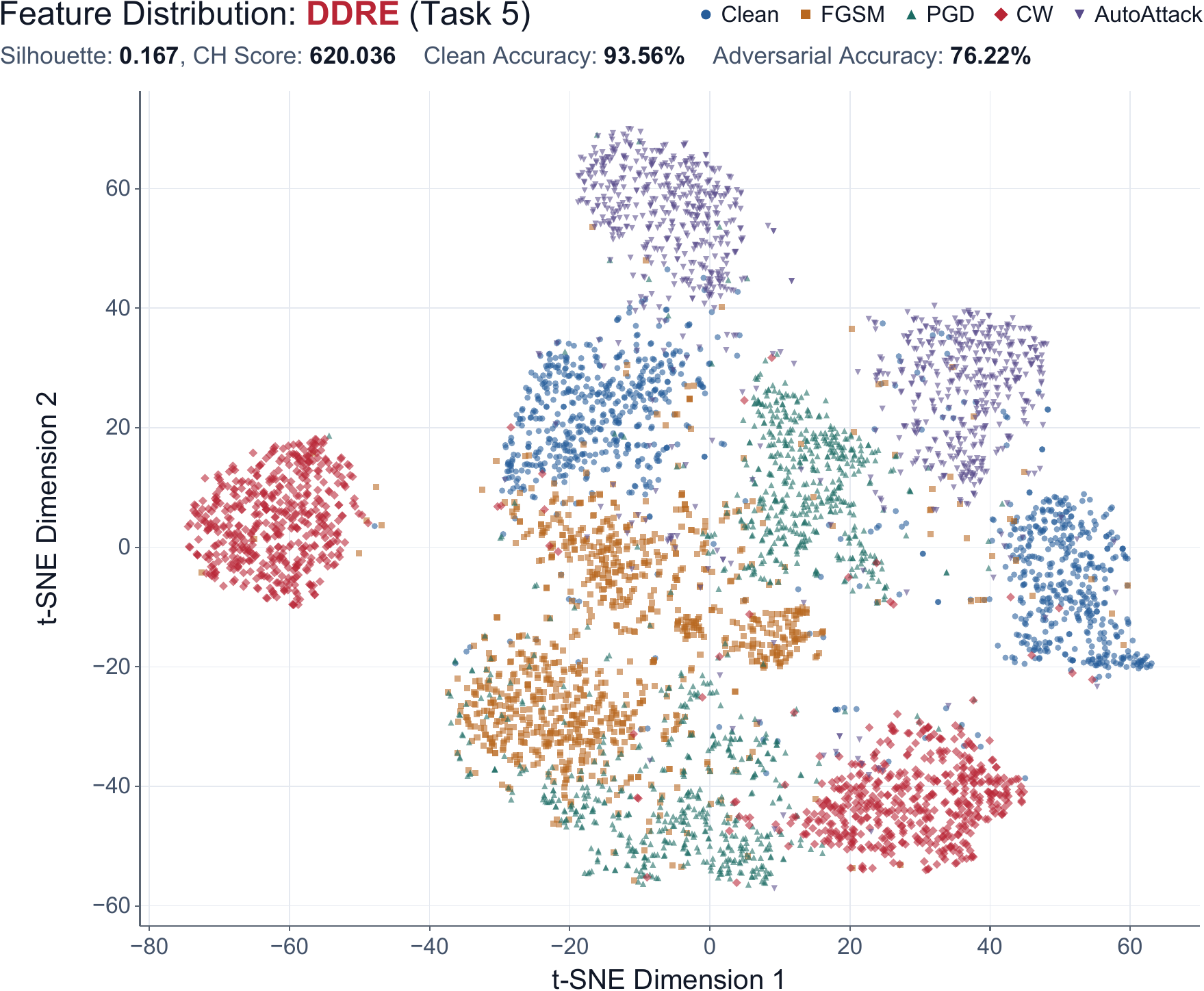}}
    \caption{Feature distributions of AIR and DDRE on CIFAR-10 for clean samples (Task~1) and after the complete None-FGSM-PGD-CW-AutoAttack task sequence (Task~5).}
    \label{fig:feature_distributions}
\end{figure}

\subsubsection{Feature Distributions Across Tasks}
Figure~\ref{fig:feature_distributions} compares AIR and DDRE at the first and fifth CIFAR-10 checkpoints. After the fifth task, the Calinski--Harabasz indices are 620.036 for DDRE and 161.823 for AIR. Their silhouette scores are 0.167 and 0.073, respectively. At the final CIFAR-10 checkpoint, DDRE has a higher Calinski--Harabasz index and silhouette score than AIR, indicating more compact and better-separated groups in the feature representation shown in Fig.~\ref{fig:feature_distributions}.

\noindent \textbf{Calinski--Harabasz (CH) Score.} As a complementary clustering quality metric, we employ the Calinski--Harabasz Index~\cite{calinski1974dendrite}, also known as the Variance Ratio Criterion. Let $n$ be the total number of samples, $k$ be the number of clusters, $\mathbf{z}_i$ denote the feature representation of the $i$-th sample, $\boldsymbol{\mu}_C$ be the centroid of cluster $C$, and $\boldsymbol{\mu}$ be the global centroid of all samples. The within-cluster scatter matrix $\mathbf{W}_k$ and the between-cluster scatter matrix $\mathbf{B}_k$ are defined as:
\begin{equation}
\begin{aligned}
    &\mathbf{W}_k = \sum\nolimits_{C=1}^{k} \sum_{i \in C} (\mathbf{z}_i - \boldsymbol{\mu}_C)(\mathbf{z}_i - \boldsymbol{\mu}_C)^\top, \\
    &\mathbf{B}_k = \sum\nolimits_{C=1}^{k} |C| (\boldsymbol{\mu}_C - \boldsymbol{\mu})(\boldsymbol{\mu}_C - \boldsymbol{\mu})^\top.
\end{aligned}
\end{equation}
The CH Score is then given by:
\begin{equation}
\text{CH} = \frac{\operatorname{tr}(\mathbf{B}_k) / (k - 1)}{\operatorname{tr}(\mathbf{W}_k) / (n - k)},
\end{equation}
where $\operatorname{tr}(\cdot)$ denotes the trace. A larger index indicates greater between-cluster scatter relative to within-cluster scatter after adjustment for the degrees of freedom.

\section{Conclusion}

DDRE adapts a frozen clean feature map to successive attacks by updating a selected residual expert. Its dependence penalty encourages expert specialization, and its router selects an expert for each test image without an attack label. In the CIFAR-10 reuse study, three experts served the clean task and four attacks. The two reused experts finished within 0.87 percentage points of their respective accuracies on the attacks for which they were created. In the separate evaluation with attacks directed at each trained model, DDRE achieved the highest final accuracy among the compared methods on all four attacks.



\bibliographystyle{IEEEtran}
\bibliography{TPAMI}

\vspace{-40pt}
\begin{IEEEbiography}
[{\includegraphics[width=1in,height=1.25in,clip,keepaspectratio]{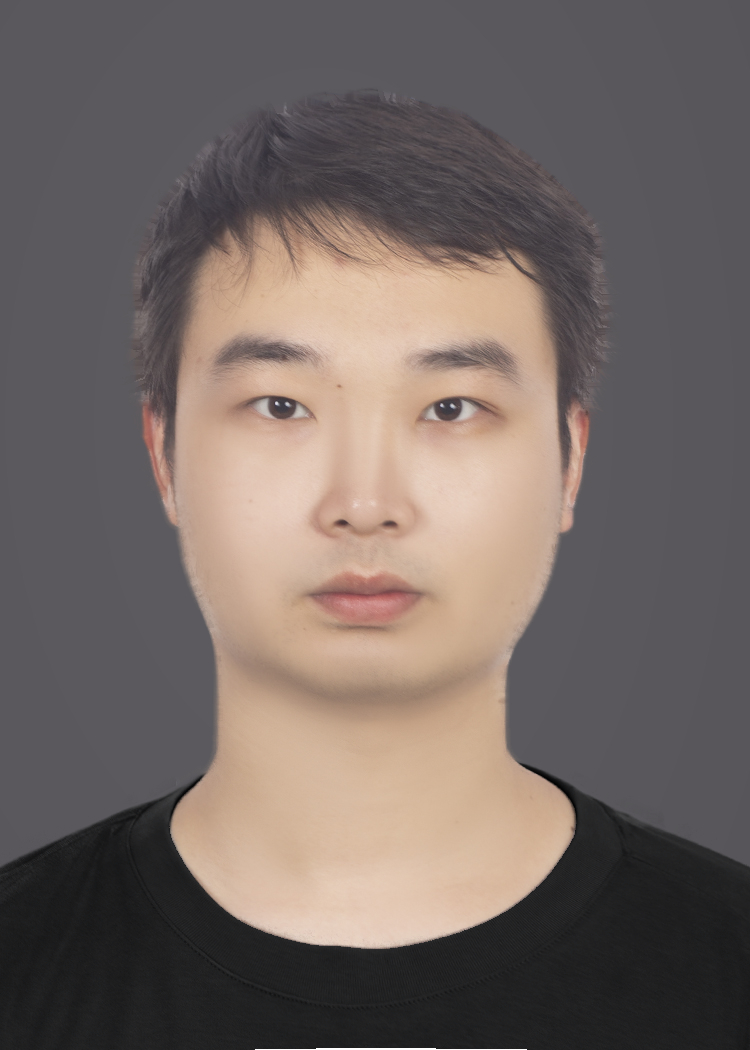}}]{Yusen Chen} is currently pursuing the master degree at University of Electronic Science and Technology of China (UESTC). He received the bachelor degree from Nanjing University of Information Science and Technology, China, in 2023. His research interests include continual learning and deep learning.
\end{IEEEbiography}
\vspace{-40pt}
\begin{IEEEbiography}
[{\includegraphics[width=1in,height=1.25in,clip,keepaspectratio]{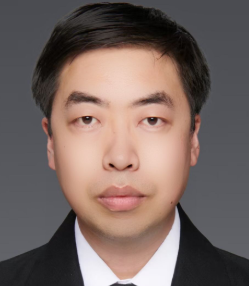}}]{Fei Ye} is currently a full professor at University of Electronic Science and Technology of China (UESTC). He got the PhD degree from University of York. He received the bachelor degree from Chengdu University of Technology, China, in 2014 and the master degree in computer science and technology from Southwest Jiaotong University, China, in 2018. His research topics includes deep generative image models, lifelong learning and mixture models.
\end{IEEEbiography}
\vspace{-30pt}
\begin{IEEEbiography}
[{\includegraphics[width=1in,height=1.25in,clip,keepaspectratio]{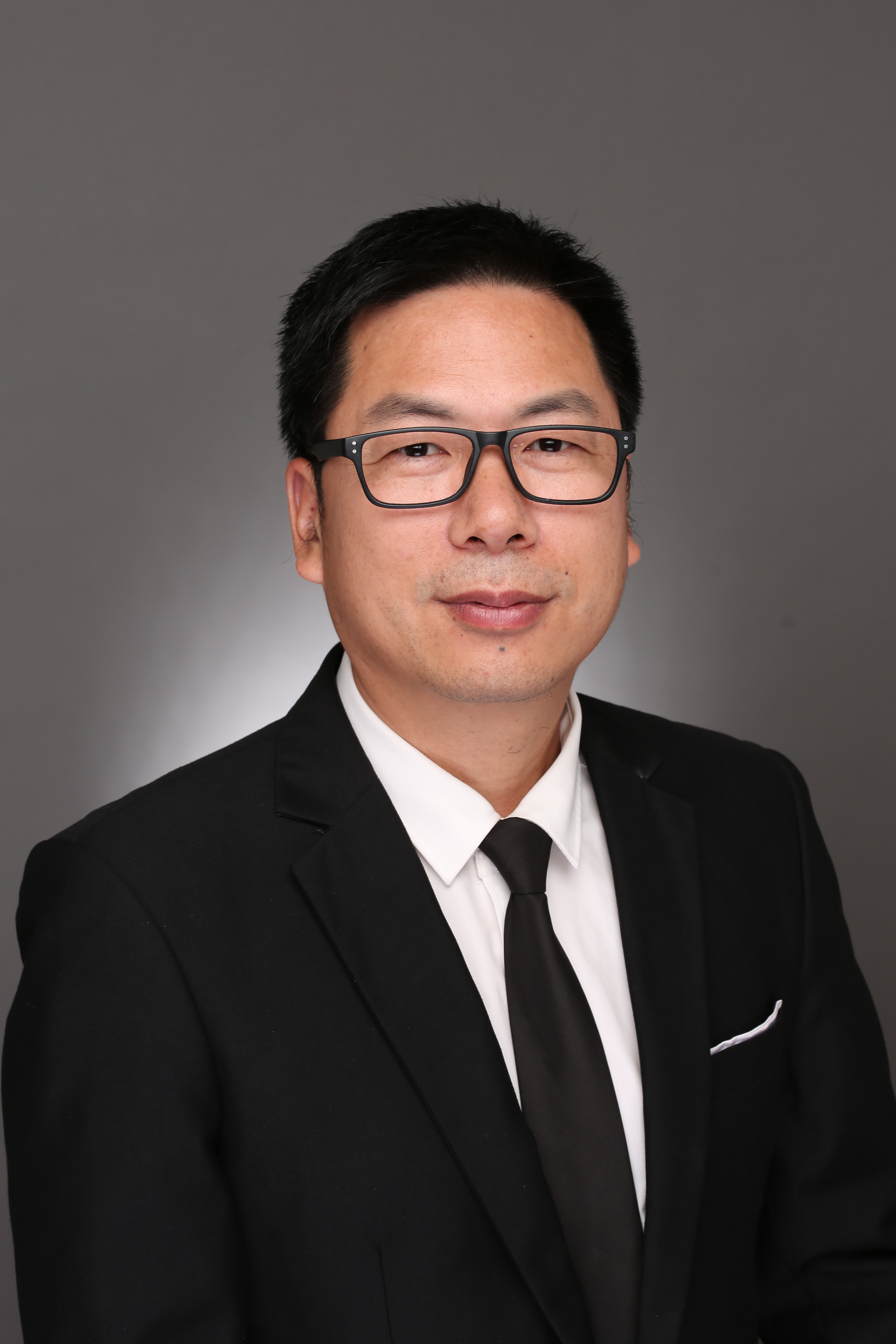}}]{Qihe Liu} received the B.S. degree in mathematics from Sichuan Normal University, Chengdu, China, in 1995, the M.S. degree in mathematics from Sichuan University, Chengdu, China, in 1998, and the Ph.D. degree in computer application technology from the University of Electronic Science and Technology of China (UESTC), Chengdu, China, in 2005. Since 1998, he has been with the School of Computer Science and Engineering, UESTC, where he is currently an Associate Professor. 
\end{IEEEbiography}
\vspace{-40pt}
\begin{IEEEbiography}
[{\includegraphics[width=1in,height=1.25in,clip,keepaspectratio]{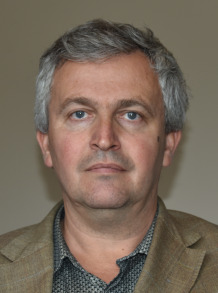}}]{Adrian G. Bors}
(Senior Member, IEEE) is an Associate Professor of Computer Science at the University of York, U.K. He earned an M.Sc. in electronics engineering from the Polytechnic University of Bucharest in 1992 and a Ph.D. in informatics from the Aristotle University of Thessaloniki in 1999. He held a visiting position at Mohamed bin Zayed University of Artificial Intelligence. His research interests include continual learning, computer vision, and digital watermarking.
\end{IEEEbiography}
\vspace{-40pt}
\begin{IEEEbiography}
[{\includegraphics[width=1in,height=1.25in,clip,keepaspectratio]{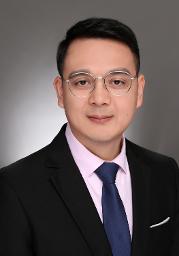}}]{Shijie Zhou} (Member, IEEE) received the Ph.D. degree in computer application technology from the University of Electronic Science and Technology of China (UESTC), Chengdu, China, in June 2004, where he has since been with the School of Computer Science and Engineering. He was a Visiting Scholar at the University of Hong Kong from September 2006 to April 2007 and at Purdue University from January 2009 to January 2010. 
\end{IEEEbiography}
\vspace{-46pt}
\begin{IEEEbiography}
[{\includegraphics[width=1in,height=1.25in,clip,keepaspectratio]{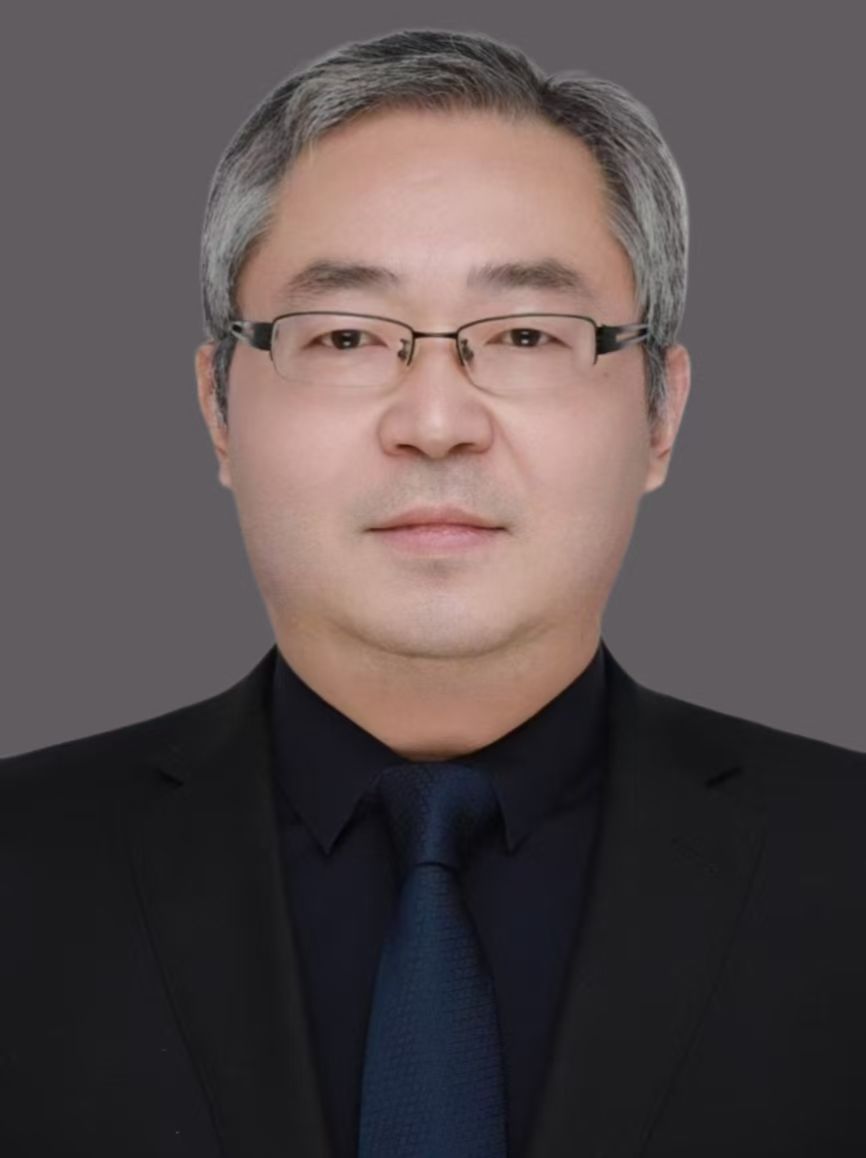}}]{Jiguo Yu} (Fellow, IEEE) received the B.S. and M.S. degrees from Qufu Normal University, Qufu, China, and the Ph.D. degree from Shandong University, Jinan, China. He is currently a Professor with the School of Information and Software Engineering, University of Electronic Science and Technology of China (UESTC), Chengdu, China. He was previously a Professor and Dean with the School of Computer Science and Technology, Qilu University of Technology, Jinan, China, and a Professor with Qufu Normal University. 
\end{IEEEbiography}

\end{document}